\pdfoutput=1

\documentclass[10pt,twocolumn,letterpaper]{article}

\usepackage[pagenumbers]{cvpr}

\usepackage{multirow}
\usepackage{array}

\newcommand{\groupcheck}{multi-correspondence verification}
\newcommand{\Groupcheck}{Multi-correspondence verification}
\newcommand{\refcheck}{reference-level verification}
\newcommand{\Refcheck}{Reference-level verification}
\newcommand{\instcheck}{instance-level verification}
\newcommand{\Instcheck}{Instance-level verification}

\definecolor{cvprblue}{rgb}{0.21,0.49,0.74}
\usepackage[pagebackref,breaklinks,colorlinks,allcolors=cvprblue]{hyperref}

\title{Don't \textit{Put New Wine in Old Bottles}: \\ Goal-Conditioned Redesign for Creative Ads via Design Knowledge Transfer}

\author{Minyan Luo$^{1,2}$ \quad Fan Tang$^{3}$ \quad Meng Zhao$^{2}$ \quad Xincan Wang$^{4}$ \quad Tong-Yee Lee$^{5}$ \quad Weiming Dong$^{1*}$\\[0.5em]
{\small $^1$Institute of Automation, Chinese Academy of Sciences \quad $^2$University of Chinese Academy of Sciences}\\
{\small $^3$University of Science and Technology Beijing \quad $^4$Shanghai Theatre Academy \quad $^5$National Cheng Kung University}\\
{\small $^*$Corresponding author}
}

\begin{document}
\twocolumn[{%
\renewcommand\twocolumn[1][]{#1}%
\maketitle
\begin{center}
\centering
\includegraphics[width=\textwidth]{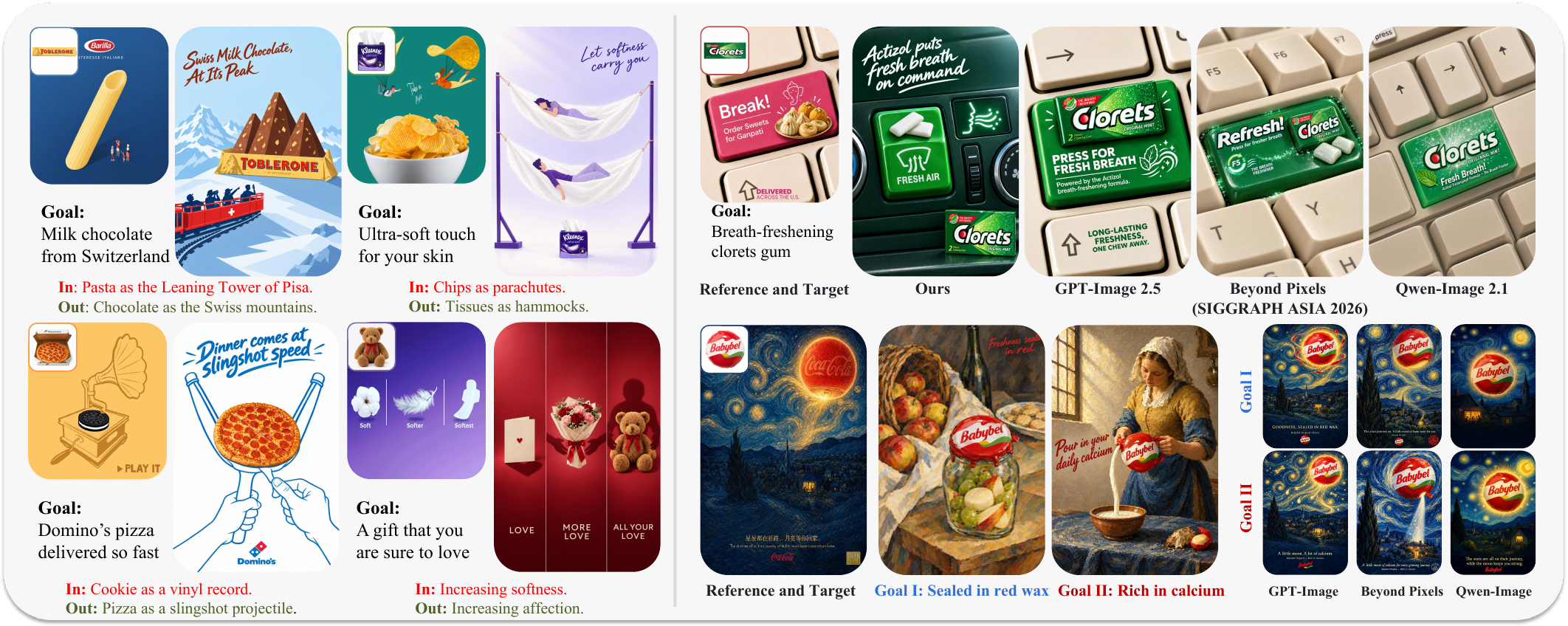}
\captionof{figure}{It keeps the creative role the product plays in the reference and redesigns the picture for the new advertising goal, rather than putting the new wine (the new product and goal) into the old bottle (the reference scene).\textbf{Left:} references and our outputs (\textbf{In} and \textbf{Out} give the creative role in the reference and in our output for understanding). \textbf{Top right:} comparison with the GPT-Image, Beyond Pixels~\cite{xu2026beyondpixels}, and Qwen-Image. \textbf{Bottom right:} for two goals of Babybel, the baselines keep the \emph{Starry Night} scene, whereas our method redesigns the picture for each goal: a still life for the red wax seal and a milkmaid pouring milk for calcium.}
\label{fig:teaser}
\end{center}
\vspace{1em}
}]

\begin{abstract}
Existing reference-based creative transfer tends to remain close to the scene and composition of the reference. 
Even when an advertising goal is supplied, the reference image remains the stronger condition and the goal does not decide what is redesigned.
To bridge this gap, we propose goal-conditioned redesign by Concept-Knowledge Design Encoding, recording the creative role to keep and the elements to redesign; this design knowledge, rather than the reference image, is transferred to the new product.
Goal-Conditioned Design Transfer redesigns the scene, objects and slogan from the design knowledge, the product and the goal. 
Furthermore, to test that the knowledge records the role rather than one picture, multi-level verification reconstructs the reference, checks each output and compares outputs across products.
On 232 reference--product pairs, our method achieves better idea consistency and goal communication compared with existing methods. 
Besides, we set up a new evaluation protocol for delayed recall of the advertising goal, showing that our method outperforms state-of-the-art methods and commercial models both immediately and one day later.
\end{abstract}

\section{Introduction}
\label{sec:intro}

Advertisement generation is widely used in marketing to present a product.
A creative advertisement, however, does not aim only to present the product more attractively: if the picture carries a visual idea, viewers remember creative advertisements better than literal depictions~\cite{scott1994images,mcquarrie2003visual}.
Designing a visual idea from scratch is difficult~\cite{aghazadeh2025cap}.
Researchers instead study how to transfer a successful creative advertisement to a new product~\cite{xu2026beyondpixels}.
A new product also brings its own advertising goal, the message the new advertisement should convey (\cref{fig:teaser}).

Existing transfer methods differ in what they take from the reference advertisement.
Direct generation gives the reference image, the new product, and the goal to an image generation model~\cite{openai2025gptimage,qwen2026image21}, and the output tends to stay close to the reference scene and composition.
Other methods take only part of the reference: blending methods recombine its visible elements~\cite{chilton2019visiblends,wang2023popblends}, and Beyond Pixels~\cite{xu2026beyondpixels} extracts a metaphor schema to search for new carriers, the objects an advertisement brings in to carry its message.
However, the schema is read for the reference message, and Beyond Pixels takes no goal, so the new carriers still serve the old message.
In \cref{fig:teaser}, all three keep the keyboard of the reference and swap only the gum; in the bottom right, they keep the Starry Night scene of the reference under both goals.
In both lines of work, the reference rather than the goal decides what is kept and what is redesigned.

Letting the goal decide requires a representation of the reference in which the goal is an input and the carrier can be replaced.
The schema of Beyond Pixels follows conceptual blending~\cite{fauconnier2003way}, in which the message emerges from blending a subject with a carrier. A new carrier is searched to fit the schema of the reference, and the schema has no slot for a user-specified goal.
Concept-Knowledge (C-K) design theory~\cite{hatchuel2009ck} orders the design the other way. It starts from a concept that names only the product and the goal, and adds a role the product does not literally have, licensed by knowledge.
The carrier then follows from the goal, and the reference scene becomes one realization of the role, so design knowledge written in C-K form lets the goal decide what is redesigned.
A finished advertisement, however, does not mark which elements carry the role, and ad understanding recovers its message or rhetorical type rather than the role-carrying elements~\cite{hussain2017ads,ye2018advise}.
Design knowledge read from one advertisement may also lose the role or absorb the reference scene, and critique that checks an output against its own prompt~\cite{madaan2023selfrefine,venkatesh2025crea} still passes an output faithful to the flawed knowledge.
Two challenges follow: reading an ad into design knowledge the goal can act on, and verifying that the knowledge records the role rather than one picture.

To address both challenges, we formulate the task as design knowledge transfer, in which design knowledge rather than the reference image moves to the new product, and propose a multi-agent framework for goal-conditioned redesign.
Concept-Knowledge Design Encoding reads the reference into design knowledge in C-K form and marks each element as kept or redesigned.
To avoid copying the reference scene, Goal-Conditioned Design Transfer redesigns the scene, objects and slogan from the design knowledge and goal.
Furthermore, to verify the design knowledge, multi-level verification redraws the reference from the design knowledge, checks that outputs convey the goal without the reference scene, and compares outputs across product domains.
On 232 reference--product pairs, our method keeps the role while redesigning the picture, and conveys the goal, better than state-of-the-art methods and commercial models, as scored by Idea Consistency and Goal Communication.
Since creative advertisements are remembered better than literal depictions, we also test what viewers remember with a new evaluation protocol for delayed recall of the advertising goal~\cite{till2005recall}.
Our main contributions are as follows:
\begin{itemize}
  \item We introduce design knowledge transfer for creative ads by formalizing in C-K theory the creative role a product keeps when its advertising goal is replaced.
  \item We propose a multi-agent framework for goal-conditioned redesign with multi-level verification of design knowledge.
  \item We set up a new protocol for delayed recall of the advertising goal, and results show that our method outperforms state-of-the-art methods and commercial models both immediately and one day later.
\end{itemize}
\section{Related Work}
\label{sec:related}
\paragraph{Advertising image generation.}
Existing methods place a product in a scene~\cite{cao2024product2img,tang2025ata,chen2026refadgen}, pair it with a human model~\cite{chen2024shoemodel,liu2026hifiinpaint}, lay it out as a poster~\cite{lin2023autoposter,gao2025postermaker,chen2026posteromni}, or optimize it for click-through rate~\cite{du2024reliable,yang2024cg4ctr,chen2025ctr}.
In each setting, the image content is fixed by the product, a prompt, or a slogan, and a ``reference'' is the product image to be preserved~\cite{chen2026refadgen,liu2026hifiinpaint}.
Our reference is another advertisement, and the system decides what to show.
CAP~\cite{aghazadeh2025cap} finds that text-to-image models still fall short of persuasive and creative images.
Concurrently, AdMuse~\cite{luo2026admuse} draws ideas from a library of creative skills distilled from collected advertisements, whereas we take the idea from a reference the user chooses.
Ad understanding datasets~\cite{hussain2017ads,ye2018advise}, however, annotate what an advertisement means, not which elements realize its idea and which can be replaced.
\paragraph{Creative generation and transfer.}
Creative generation fuses concepts or raises image novelty~\cite{richardson2024conceptlab,li2024tp2o,sun2025creativeblends,han2026creward} without asking the image to convey a goal.
Metaphor-to-image methods render a metaphor stated in text~\cite{chakrabarty2023ispy,koushik2025mindseye}, so the idea is fixed before generation.
Example-based methods blend visible elements of references~\cite{chilton2019visiblends,wang2023popblends,choi2024creativeconnect} or transfer the edit of an example pair~\cite{gu2024analogist,chen2025edittransfer,gong2025relationadapter}, carrying over appearance or a visual change rather than the idea.
General-purpose image models accept a reference advertisement and an instruction~\cite{openai2025gptimage,qwen2026image21} but tend to keep its scene.
Beyond Pixels~\cite{xu2026beyondpixels} transfers a metaphor schema distilled from a reference to a new subject, without a goal.
Our design knowledge instead starts from the product and the user's goal and, in C-K form, records why the reference chose its carrier.
Replacing it with the Beyond Pixels schema in our framework lowers all four scores under both judges (Sec.~\ref{sec:exp_ablation}).
\paragraph{Verification in agentic generation.}
Self-refinement lets a model critique and revise its own output~\cite{madaan2023selfrefine,shinn2023reflexion}, and in image generation, CREA~\cite{venkatesh2025crea} judges each image against creativity principles and Beyond Pixels~\cite{xu2026beyondpixels} backtracks from a failed output to its schema.
Each check examines one output at a time and revisits the reading of the reference only after an output fails.
We instead test the design knowledge before transfer by redrawing the reference from it, read each output blind to its prompt, and transfer one reference to several products to separate a failed transfer from flawed design knowledge.

\section{Goal-Conditioned Redesign}
\label{sec:method}

\begin{figure}[t]
\centering
\includegraphics[width=\linewidth]{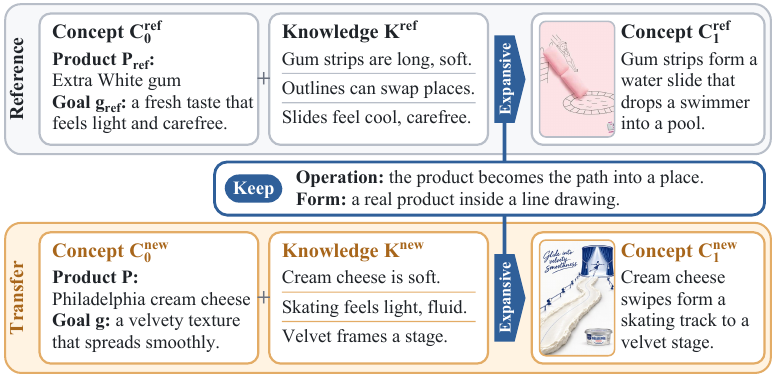}
\caption{Concept-Knowledge Design Encoding.}
\label{fig:ck}
\end{figure}

\begin{figure*}[t]
\centering
\includegraphics[width=\textwidth]{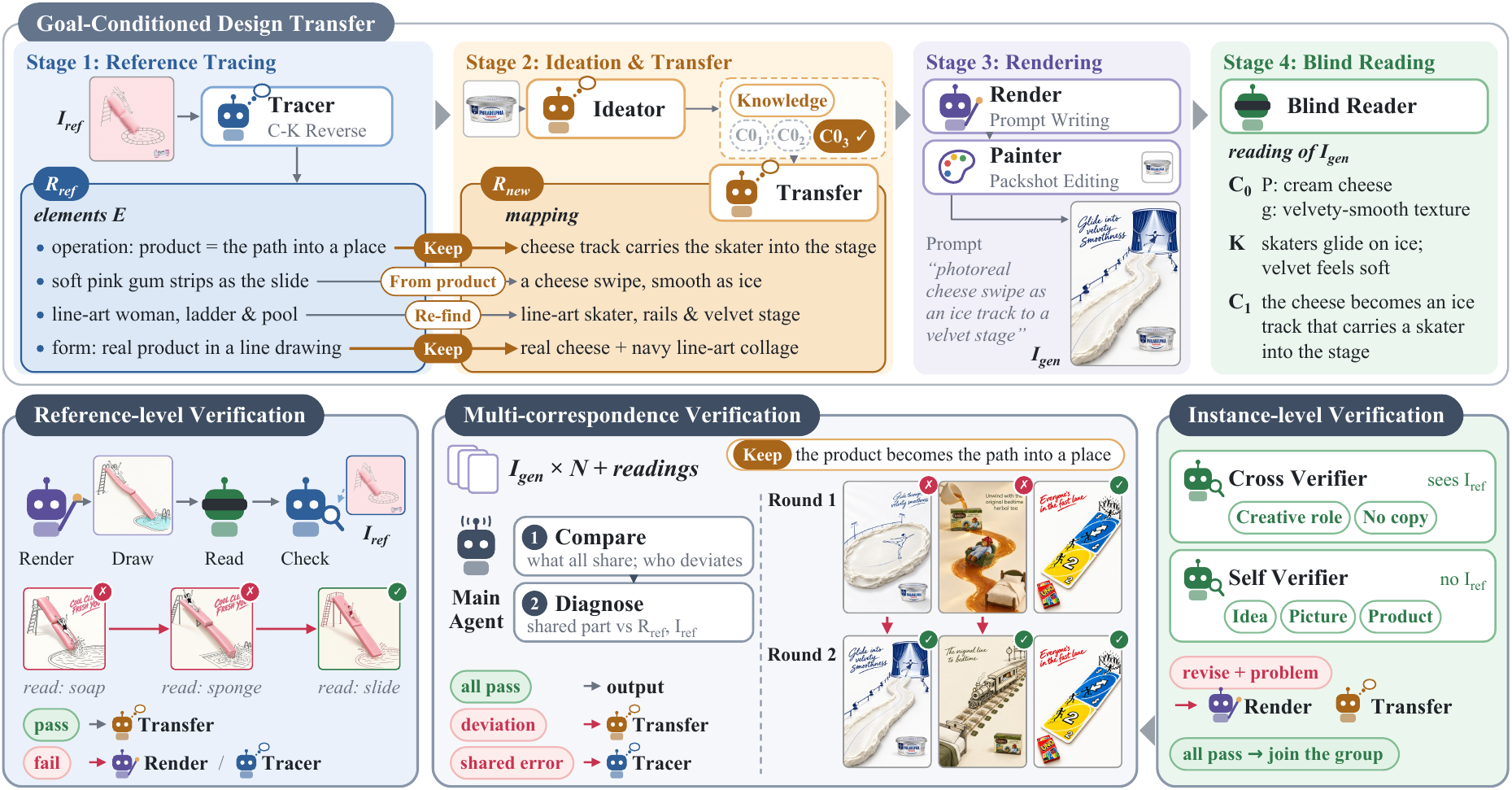}
\caption{Overview of our framework. In round~1 of \groupcheck{}, the two left outputs pass \instcheck{} but are returned to the Transfer Agent; all three pass in round~2.}
\label{fig:pipeline}
\end{figure*}

Given a reference advertisement $I_{\mathrm{ref}}$, a new product $P$ with its photograph $I_P$, and an advertising goal $g$, the framework generates an advertisement $I_{\mathrm{gen}}$ that conveys $g$ through the creative role the product plays in $I_{\mathrm{ref}}$ (\cref{fig:pipeline}).
The Tracer Agent reads the reference into its design knowledge $R_{\mathrm{ref}}$ (\cref{sec:encoding}), the Transfer and Render Agents turn $R_{\mathrm{ref}}$ into the new advertisement (\cref{sec:transfer}), and verification checks the design knowledge at three levels, returning each failure to the agent responsible (\cref{sec:verification}).

\subsection{Concept-Knowledge Design Encoding}
\label{sec:encoding}

We encode the reference with Concept-Knowledge (C-K) design theory~\cite{hatchuel2009ck}, which describes design as reasoning between two spaces.
The knowledge space $K$ holds propositions whose truth is known, and the concept space $C$ holds propositions that $K$ cannot decide.
A design starts from a concept and adds attributes to it.
When the attribute is absent from the definition of the object, the step is an \emph{expansive partition}, which yields a new concept $C_1$ supported by $K$.
For an advertisement, the concept is $C_0=(P,g)$, ``an advertisement for $P$ that conveys $g$,'' and a creative advertisement is an expansive partition of $C_0$.
In \cref{fig:ck}, gum strips become a water slide that drops a swimmer into a pool, supported by the knowledge that gum strips are long and soft and that slides feel carefree.
The water slide is the \emph{carrier}, an object the advertisement brings in from outside the product.
Since $C_0$ names no carrier, the water slide enters at the expansive partition, chosen to convey the carefree goal.
A new goal can therefore bring in a different carrier, whereas conceptual blending~\cite{fauconnier2003way} takes the carrier as an input and fixes it in advance.

To mark which elements of the picture carry the creative role and which are redesigned, we record the \emph{design knowledge} of an advertisement, its C-K chain from $C_0$ to $C_1$ together with the picture elements that realize it, as
\begin{equation}
\begin{aligned}
R&=(C_0,\ K,\ C_1,\ E),\qquad E=\{e_j\},\\
e_j&=(\text{content},\ \text{function},\ \text{label}),
\end{aligned}
\label{eq:dk}
\end{equation}
where $E$ lists the elements of the picture that realize $C_1$, and each label is one of:
\begin{itemize}
  \item \emph{Keep}: the operation between the product and the carrier, with any presentation form needed to recognize it.
  \item \emph{From product}: the product and the aspect of it that does the work.
  \item \emph{Re-find}: the carrier, whose function records why viewers recognize it and how it conveys the goal.
  \item \emph{Rewrite}: the slogan, written for the goal.
\end{itemize}
The \emph{Keep} elements, denoted $E_{\mathrm{keep}}$, form the creative role.

\subsection{Goal-Conditioned Design Transfer}
\label{sec:transfer}

The reference image would outweigh the goal and pull the new design toward the reference scene, so Goal-Conditioned Design Transfer receives only $R_{\mathrm{ref}}$, $P$, and $g$, without the reference image or the reference slogan.
The goal $g$ can be given by the user; otherwise an Ideator Agent generates candidate goals for $P$ without seeing the reference, and one of them is drawn as $g$.
The Ideator Agent also lists knowledge related to $P$, which supplies the product facts in $K^{\mathrm{new}}$.
From these inputs, the Transfer Agent writes the design knowledge $R_{\mathrm{new}}$ of the new advertisement:
\begin{equation}
\begin{aligned}
&R_{\mathrm{new}}=\mathrm{Transfer}(R_{\mathrm{ref}},\ P,\ g),\\
&\text{s.t.}\ \ C_0^{\mathrm{new}}=(P,g),\quad E_{\mathrm{keep}}^{\mathrm{new}}=E_{\mathrm{keep}}^{\mathrm{ref}}.
\end{aligned}
\label{eq:constraint}
\end{equation}
The advertising goal decides everything else. Product elements come from $P$, each carrier is found anew by the reasons in its function, and the slogan is rewritten for $g$.
New knowledge $K^{\mathrm{new}}$ about $P$ and $g$ supports the resulting concept $C_1^{\mathrm{new}}$.

$R_{\mathrm{new}}$ then specifies the full picture and the slogan.
The Render Agent compiles it into an editing prompt, and Painter, an image-editing model, applies the prompt to the product photograph $I_P$ to produce $I_{\mathrm{gen}}$.

\subsection{Multi-Level Verification of Design Knowledge}
\label{sec:verification}

Reading a single picture, the Tracer Agent can miss part of the creative role or take details of the reference picture as part of it, and every output inherits the error.
Checking an output against $R_{\mathrm{new}}$ or its prompt cannot catch such an error, so we check the design knowledge against the reference at three levels.
At each level, a Blind Reader that sees only the image reads it into design knowledge; verifiers judge this reading, and the agent at fault revises within a fixed budget.

\paragraph{\Refcheck.}
Before any transfer, the Render Agent redraws the reference from $R_{\mathrm{ref}}$ alone, and the Reference Verifier compares the reading of the redrawing with $I_{\mathrm{ref}}$.
If the redrawing misses part of the creative role because $R_{\mathrm{ref}}$ omits it, the Tracer Agent revises $R_{\mathrm{ref}}$; a reference that still fails after the budget is rejected.

\paragraph{\Instcheck.}
Each output is checked by two verifiers.
The Cross Verifier sees the reference and checks that the output keeps the creative role of $R_{\mathrm{ref}}$ without copying an object or the slogan of the reference.
The Self Verifier does not see the reference and checks that the output works as an ad on its own. It conveys $g$ through an idea which is unexpected yet reasonable, the picture is plausible with correct text, and the product is recognizable.

\paragraph{\Groupcheck.}
A single output cannot show whether $R_{\mathrm{ref}}$ separates the creative role from the reference picture: a transfer that drops part of the creative role can still look valid, and design knowledge that keeps details of the reference picture still passes \refcheck{}, because its redrawing matches the reference.
We therefore transfer one reference to $n$ products from different domains, including $P$, each with its own goal.
Since these products share few properties, what all outputs share comes from the design knowledge.
A Main Agent first compares the outputs and their readings without the reference, and then checks the shared part against $R_{\mathrm{ref}}$ and $I_{\mathrm{ref}}$.
Outputs that miss part of the creative role are redone by the Transfer Agent, while an error shared by all outputs lies in $R_{\mathrm{ref}}$, which the Tracer Agent revises and \refcheck{} verifies again.

\section{Experiments}
\label{sec:exp}
\begin{figure}[t]
\centering
\includegraphics[width=\linewidth]{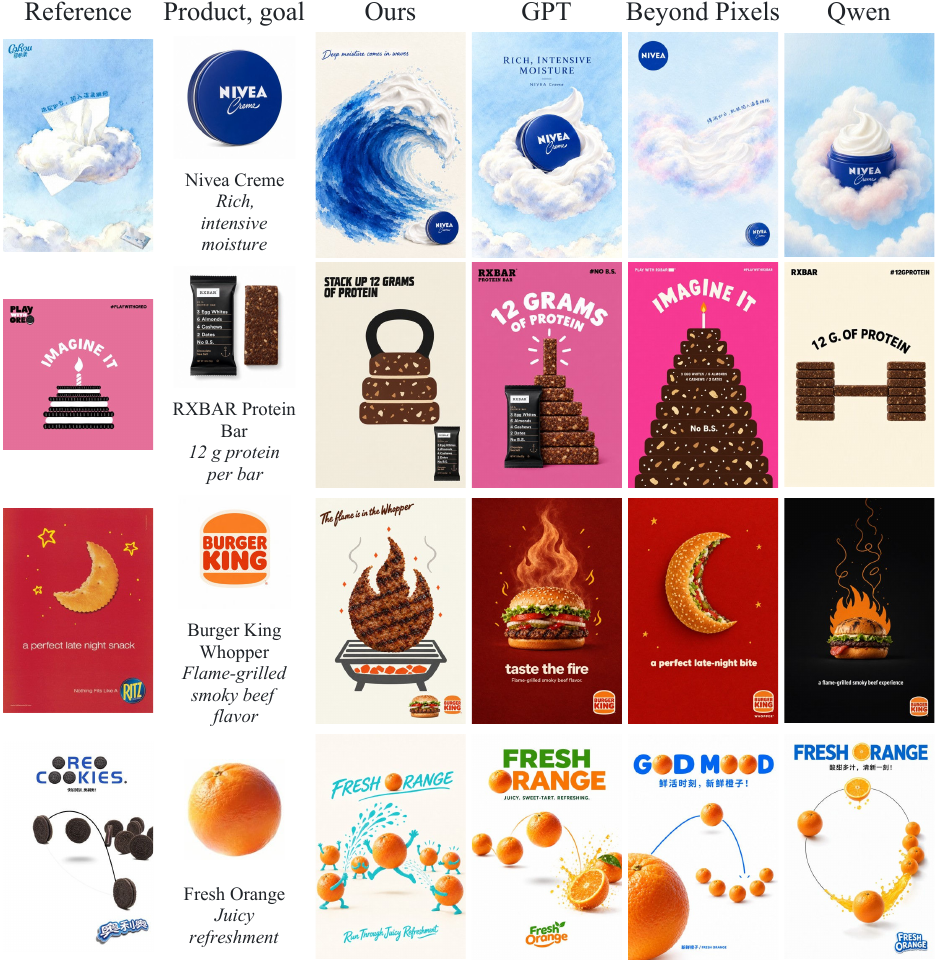}
\caption{Comparison with the baselines.}
\label{fig:baselines}
\end{figure}

\subsection{Experimental Settings}
\label{sec:exp_setup}

\paragraph{Baselines.}
We compare with Beyond Pixels~\cite{xu2026beyondpixels} and two direct prompting baselines, i.e., GPT (GPT-5.6-Sol~\cite{openai2026gpt56} and GPT-Image-2.5~\cite{openai2025gptimage}, the same models as our framework) and Qwen (Qwen3.8-27B~\cite{qwen2026qwen38} and Qwen-Image-2.1~\cite{qwen2026image21}).
In each baseline, the language model receives the reference, the product, and the goal in a single call and writes one prompt, from which the image model renders the ad.
Beyond Pixels runs its released prompts on the same models as ours and takes no goal.

\paragraph{Dataset.}
We collect 2,194 reference ads from public platforms such as Pinterest and Xiaohongshu.
Seven practitioners with professional design experience independently judge whether each ad conveys a clear advertising goal.
We regard an ad as conveying one when at least four of the seven agree, which holds for 1,681 ads; the other 513 are creative but convey no clear goal (supplementary materials).
We select 125 references with a clear goal and 33 without, and pair each with randomly sampled products from five domains (food and beverages, personal care and beauty, household goods, fashion and sports, and electronics and entertainment), which gives 232 pairs with 183 products.
The Ideator Agent, without seeing the reference, lists several selling points of the product as candidate goals, and one of them is drawn as the goal (\cref{sec:transfer}). All goal-conditioned methods receive the same goal.

\paragraph{Metrics.}
We score each output on a 10-point scale with two VLM judges, Claude-Opus-5.5~\cite{anthropic2026claudeopus55} and Gemini-4-Argon~\cite{google2026gemini4argon}, which come from model families different from those used for generation:
(1)~\emph{Idea Consistency} (IC), whether the output keeps the creative idea of the reference and replaces its material, where reusing the reference's carrier or slogan counts as copying;
(2)~\emph{Adaptation Appropriateness} (AA), whether the transferred idea fits the new product;
(3)~\emph{Conceptual Integration} (CI), whether the product and the elements combined with it are integrated naturally; and
(4)~\emph{Goal Communication} (GC), whether the creative device and copy of the output convey the goal, judged without the reference.
The first three metrics are adapted from Metaphor Consistency, Analogy Appropriateness, and Conceptual Integration in Beyond Pixels~\cite{xu2026beyondpixels}. The judge prompts are in supplementary materials.

\paragraph{Implementation.}
All agents use GPT-5.6-Sol. Painter uses GPT-Image-2.5.
Each stage allows two revisions, and the Main Agent returns each group at most twice.
A run that fails, because its reference is rejected or a stage exhausts its budget, is rerun up to twice.
In the ablations, a pair that does not pass verification is scored on its last image.
Unless stated otherwise, we run without \groupcheck{} ($n=1$), which \cref{sec:exp_group} evaluates.

\subsection{Comparison with Baselines}
\label{sec:exp_compare}

\paragraph{Qualitative.}
\label{sec:exp_qual}
As shown in \cref{fig:baselines}, the baselines keep the carrier and scene of the reference and place the new product in them: the clouds, the stacked cake, the crescent moon, and the bouncing arc all remain.
GPT and Qwen then convey the goal mainly through the slogan, and Beyond Pixels~\cite{xu2026beyondpixels}, which takes no goal, follows the message of the reference and even reuses its slogan ``Imagine it''.
Our method keeps the operation of each reference and finds a new carrier through which the picture conveys the goal: the cream forms a breaking wave for deep moisture, the protein bars stack into a kettlebell, the Whopper patty takes the shape of a flame over a grill, and the oranges run and splash juice. More results are in supplementary materials.

\begin{table}[t]
\centering
\caption{Quantitative comparison with the baselines.}
\label{tab:main}
\setlength{\tabcolsep}{5pt}
\resizebox{\linewidth}{!}{%
\begin{tabular}{lcccccccc}
\toprule
& \multicolumn{4}{c}{Claude} & \multicolumn{4}{c}{Gemini} \\
\cmidrule(lr){2-5}\cmidrule(lr){6-9}
Method & IC $\uparrow$ & AA $\uparrow$ & CI $\uparrow$ & GC $\uparrow$ & IC $\uparrow$ & AA $\uparrow$ & CI $\uparrow$ & GC $\uparrow$ \\
\midrule
GPT       & 4.89 & 5.74 & 7.06 & 5.97 & 3.94 & 6.09 & 7.41 & 5.88 \\
Qwen      & 4.42 & 5.24 & 6.33 & 5.47 & 3.56 & 5.34 & 6.38 & 5.54 \\
Beyond Pixels~\cite{xu2026beyondpixels} & 4.74 & 5.34 & 7.16 & 4.55 & 4.01 & 5.96 & 7.62 & 4.38 \\
Ours  & \textbf{7.40} & \textbf{6.92} & \textbf{7.49} & \textbf{7.28} & \textbf{7.59} & \textbf{8.18} & \textbf{8.41} & \textbf{7.71} \\
\bottomrule
\end{tabular}}
\end{table}

\paragraph{Quantitative.}
\label{sec:exp_quant}
As \cref{tab:main} shows, our method outperforms all baselines on all four metrics under both judges ($p<10^{-6}$, Wilcoxon).
The largest gain is on IC: the judges attribute the low IC of the baselines to copying the carrier, layout, or slogan of the reference.
The gains on AA and GC show that the new carriers fit the product and convey its goal, and the highest CI shows that the product and the carrier are integrated naturally.
Beyond Pixels has the lowest GC under both judges, as it takes no goal.

\subsection{Ablation Study}
\label{sec:exp_ablation}

\begin{table}[t]
\centering
\caption{Ablation study on the same pairs and goals as \Cref{tab:main}.}
\label{tab:ablation}
\setlength{\tabcolsep}{3pt}
\resizebox{\linewidth}{!}{%
\begin{tabular}{@{}lcccccccc@{}}
\toprule
& \multicolumn{4}{c}{Claude} & \multicolumn{4}{c}{Gemini} \\
\cmidrule(lr){2-5}\cmidrule(lr){6-9}
Variant & IC $\uparrow$ & AA $\uparrow$ & CI $\uparrow$ & GC $\uparrow$ & IC $\uparrow$ & AA $\uparrow$ & CI $\uparrow$ & GC $\uparrow$ \\
\midrule
W/o Ref.\ Verif. & 7.13 & 6.83 & 7.26 & 7.27 & 7.24 & 7.97 & 8.03 & 7.68 \\
W/o Inst.\ Verif. & 7.17 & 6.88 & 7.32 & 7.26 & 7.22 & 7.99 & 8.11 & 7.69 \\
C-K chain $\rightarrow$ Beyond Pixels schema & 6.35 & 6.17 & 6.96 & 6.24 & 6.08 & 7.16 & 7.59 & 6.55 \\
\midrule
StrongPrompt                  & 6.35 & 6.69 & 7.46 & 6.97 & 5.34 & 7.34 & 7.98 & 7.19 \\
Equal-Budget Loop & 6.43 & 6.65 & 7.19 & 6.95 & 5.94 & 7.66 & 7.93 & 7.22 \\
\midrule
Ours                      & \textbf{7.40} & \textbf{6.92} & \textbf{7.49} & \textbf{7.28} & \textbf{7.59} & \textbf{8.18} & \textbf{8.41} & \textbf{7.71} \\
\bottomrule
\end{tabular}}
\end{table}

\begin{figure}[t]
\centering
\includegraphics[width=0.9\linewidth]{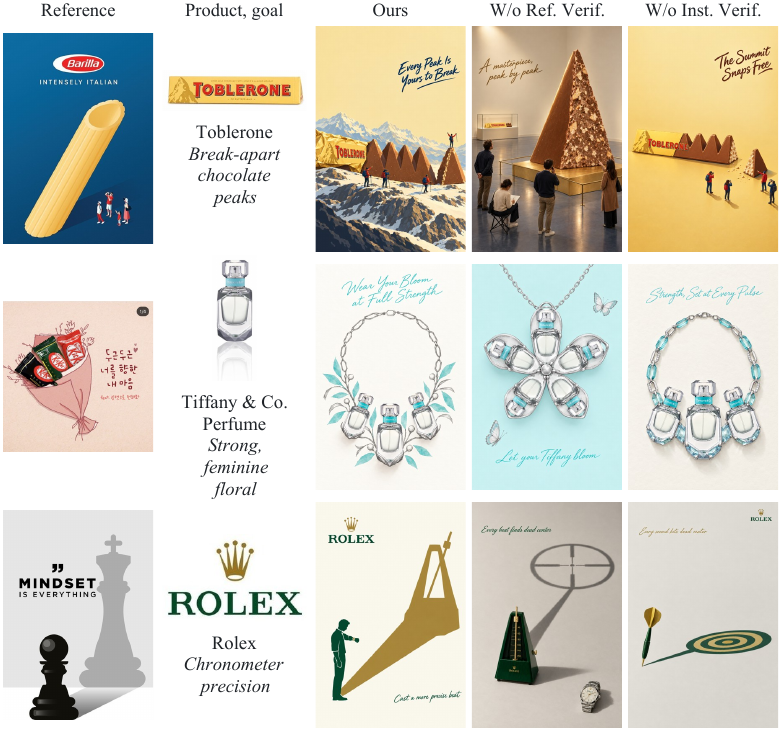}
\caption{Qualitative ablation of verification.}
\label{fig:ablation_verif}
\end{figure}

\begin{figure}[t]
\centering
\includegraphics[width=\linewidth]{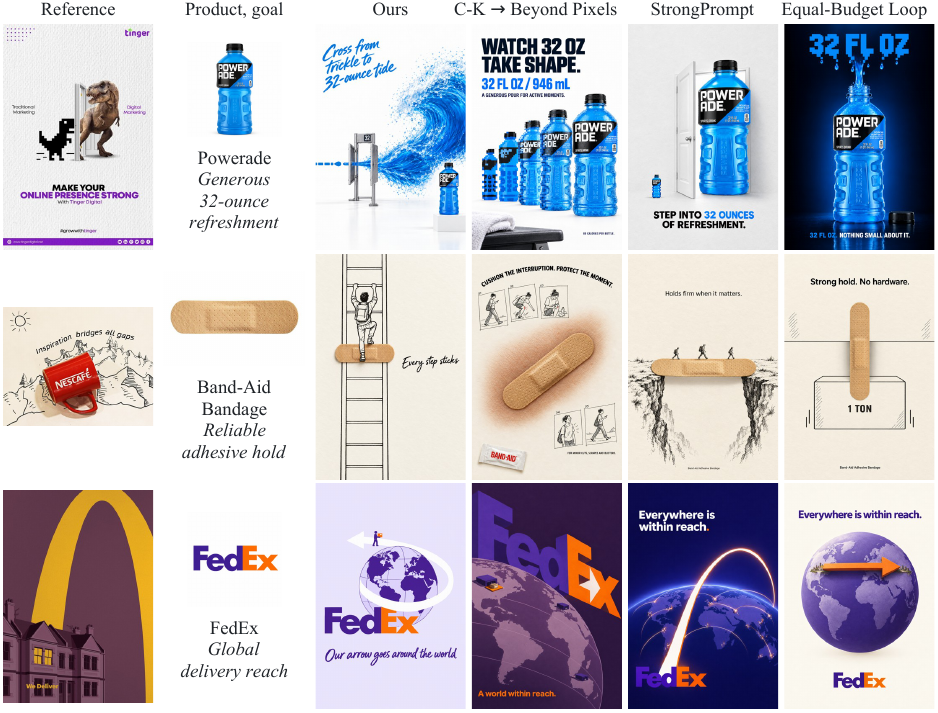}
\caption{Qualitative ablation of representation and prompting.}
\label{fig:ablation_repr}
\end{figure}

We ablate the components of our framework with the same pairs, goals, and models (\cref{tab:ablation,fig:ablation_verif,fig:ablation_repr}). The prompts of the variants are in the supplementary materials.

\paragraph{W/o Reference Verifier.}
Transfers use the chain output by the Tracer Agent without redrawing and checking the reference.
The Reference Verifier revises 82 of the 158 chains, which affects 94 pairs; on these pairs, IC drops from 7.45 to 6.78 under Claude and from 7.84 to 6.98 under Gemini.
The unchecked chains lose part of the idea (\cref{fig:ablation_verif}): for Toblerone (row~1), a museum with life-size visitors replaces the landmark admired by tiny tourists, and for Rolex (row~3), a metronome casts the shadow of a crosshair while the watch only lies beside it.
Redrawing the reference thus ensures the chain captures the idea before it is transferred.

\paragraph{W/o Instance Verifier.}
Without the Blind Reader, the Cross Verifier, and the Self Verifier, each pair takes the first image rendered from its transfer.
On the 128 affected pairs, IC drops from 7.35 to 6.94 under Claude and from 7.60 to 6.93 under Gemini.
The unchecked images drift from the reference: the Tiffany necklace becomes glossy jewelry instead of a line drawing (row~2), and the Rolex watch is never drawn, with a dart casting the shadow in its place (row~3).
Instance verification thus catches the errors introduced during transfer and rendering.

\paragraph{C-K chain $\rightarrow$ Beyond Pixels schema.}
Every step that writes or reads the chain uses the corresponding prompt of Beyond Pixels~\cite{xu2026beyondpixels} instead: Perception for the Tracer Agent and the Blind Reader, Transfer for the Transfer Agent, and Generation for the Render Agent; the verifiers check the same items on the schema.
All four scores drop under both judges, and only 183 of the 232 pairs pass verification within the budget.
Outputs written from the schema display the product instead of acting with it (\cref{fig:ablation_repr}): the Powerade bottles only grow in size, missing the transformation of the reference (row~1), and the FedEx logo only looms over a globe instead of forming the route, as the golden arches do over the house in the reference (row~3).
The C-K chain thus carries the operation of the reference to the new product more reliably than the schema.

\paragraph{StrongPrompt.}
StrongPrompt gives GPT a single prompt that defines the C-K chain, asks it to analyze the reference and write the chain and the image prompt in one pass, and generates one image without verification.
It scores below our method on all four metrics under both judges, most on IC, as its outputs keep the material of the reference and only swap in the product: a small and a large Powerade bottle stand at the same door as the two dinosaurs (row~1), and the Band-Aid takes the place of the mug as a bridge between peaks (row~2).
Defining the chain in a prompt alone thus does not reproduce the gain of our framework.

\paragraph{Equal-Budget Loop.}
The Equal-Budget Loop adds to StrongPrompt a generic reviewer that judges each image on the same items as our verifiers, and StrongPrompt revises in the same conversation.
Every pair gets three images, more than the 2.6 our method generates on average (supplementary materials), and the last one is the output.
It still scores below our method on all four metrics: the generic reviewer accepts outputs that drop the idea of the reference or copy it, as for Powerade, where only its pixel style remains (row~1).
The gain of our framework thus does not come from generating more images.

\subsection{Multi-Correspondence Verification}
\label{sec:exp_group}

\begin{figure}[t]
\centering
\includegraphics[width=0.8\linewidth]{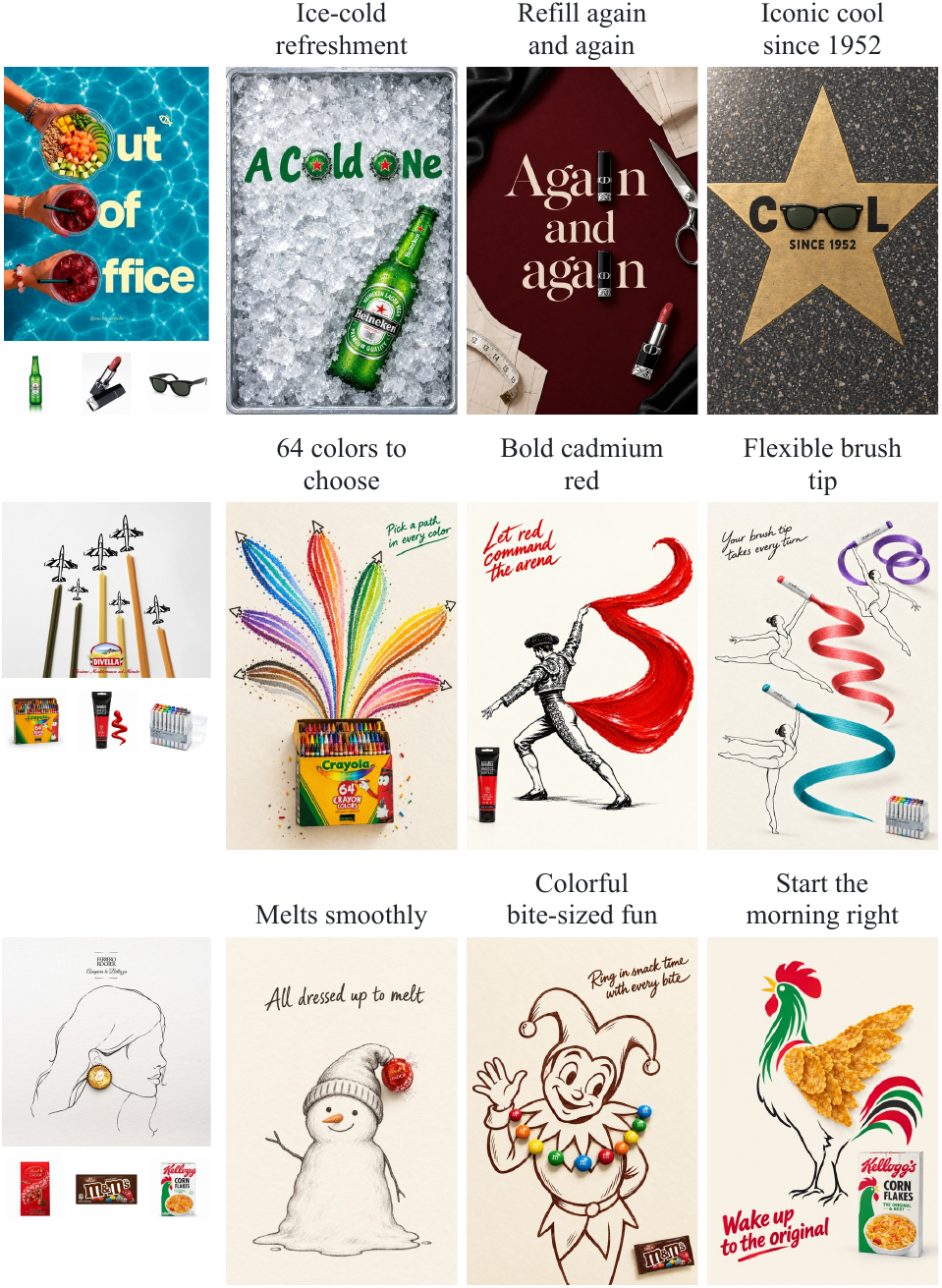}
\caption{Visual results generated in groups.}
\label{fig:same_ref_products}
\end{figure}

\begin{figure}[t]
\centering
\includegraphics[width=\linewidth]{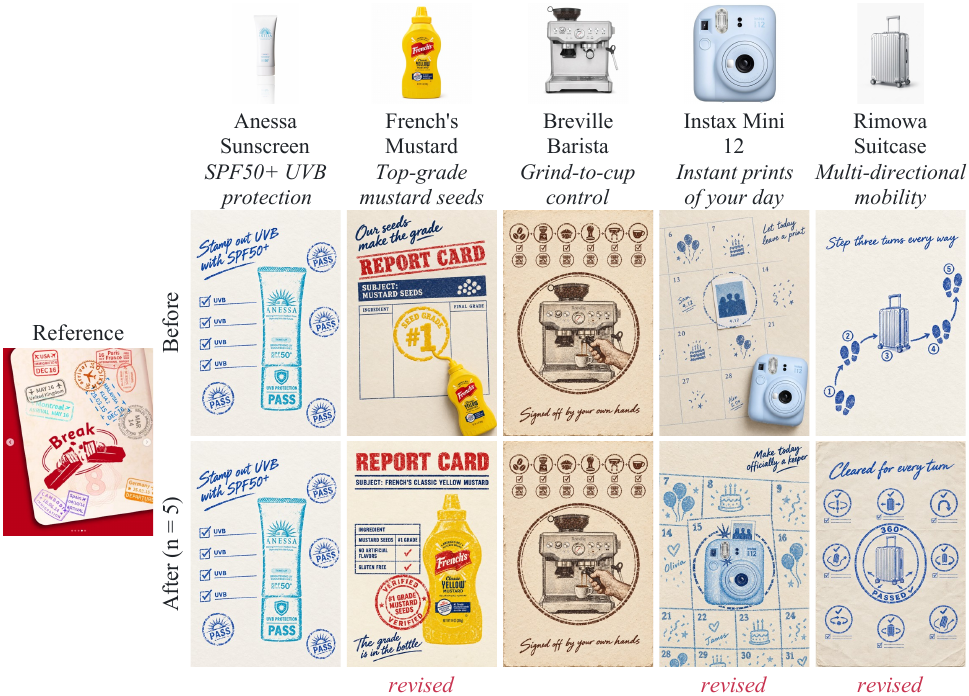}
\caption{Effect of the group on one reference and five products. \textbf{Before}: each product transferred alone ($n=1$). \textbf{After}: the same products in one group ($n=5$); \emph{revised} marks branches returned by the Main Agent, which then carry the stamping operation with material from their own product.}
\label{fig:group_size}
\end{figure}

\begin{table}[t]
\centering
\caption{Score summary for multi-correspondence verification.}
\label{tab:group}
\setlength{\tabcolsep}{2.5pt}
\resizebox{\linewidth}{!}{%
\begin{tabular}{@{}lcccccccccc@{}}
\toprule
& \multicolumn{5}{c}{Claude} & \multicolumn{5}{c}{Gemini} \\
\cmidrule(lr){2-6}\cmidrule(lr){7-11}
Setting & IC $\uparrow$ & AA $\uparrow$ & CI $\uparrow$ & GC $\uparrow$ & Avg. $\uparrow$ & IC $\uparrow$ & AA $\uparrow$ & CI $\uparrow$ & GC $\uparrow$ & Avg. $\uparrow$ \\
\midrule
$n{=}1$ & 6.50 & 6.44 & 6.96 & 7.28 & 6.80 & 5.55 & 6.93 & 7.47 & 7.79 & 6.93 \\
$n{=}3$ & 7.07 & 6.69 & 7.13 & \textbf{7.33} & 7.06 & \textbf{6.66} & \textbf{7.46} & 7.86 & \textbf{7.94} & \textbf{7.48} \\
$n{=}5$ & \textbf{7.19} & \textbf{6.75} & \textbf{7.23} & 7.32 & \textbf{7.12} & 6.53 & 7.39 & \textbf{7.89} & 7.87 & 7.42 \\
\bottomrule
\end{tabular}}
\end{table}

We consider 30 groups (150 pairs), each pairing one reference with five products from different domains. 
All settings share the chain and the first-round outputs.

\paragraph{Effect of the group.}
Group outputs share the creative idea of the reference while taking their material from their own products.
In the first row of \cref{fig:same_ref_products}, the reference spells ``Out of office'' with drinks as letters, and each output spells its slogan with its own product.
The Main Agent returns branches that drop a \emph{Keep} element, its operation, or the form that carries it, and asks the Tracer Agent to revise chains that overfit the reference or state an element too loosely.

\paragraph{Group size.}
We compare transferring each product alone ($n=1$) with grouping the first three products, the other two keeping their first-round outputs ($n=3$), or all five ($n=5$) (\cref{tab:group}).
\cref{fig:group_size} shows the branches a group revises.
Grouping improves all four metrics for both judges, especially IC and
AA: a branch that overfits the reference or states an element too
loosely is hard to judge from a single output, but stands out against
its siblings (\cref{fig:group_size}).
The scores at $n=3$ and $n=5$ differ little, so a small group already provides sufficient cross-evidence.

\subsection{User Study}
\label{sec:exp_user}

\begin{figure}[t]
\centering
\includegraphics[width=\linewidth]{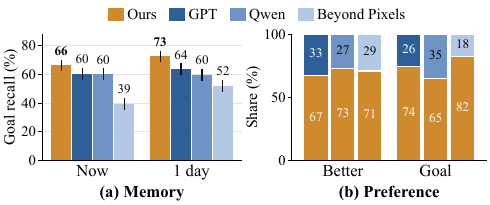}
\caption{User study. (a) Goal recall shortly after each target ad (Now) and one day later (1 day). (b) Preference against each baseline. Better: overall quality; Goal: goal communication. Ours below; baseline above.}
\label{fig:user}
\end{figure}

\begin{table}[t]
\centering
\caption{Agreement of the judges with the participant majorities and with each other; tied VLM scores count as disagreement.}
\label{tab:agree}
\setlength{\tabcolsep}{4pt}
\begin{tabular}{lccc}
\toprule
 & \multicolumn{2}{c}{Judge vs.\ participant} & Claude vs. \\
\cmidrule(lr){2-3}
 & Claude & Gemini & Gemini \\
\midrule
Better & 90\% & 90\% & 83\% \\
Goal & 85\% & 73\% & 68\% \\
\bottomrule
\end{tabular}
\end{table}

An ad is meant to convey its goal and be remembered, so we test both with 50 participants: 21 work in computer vision or graphics, and 9 have studied or worked in design, advertising, or marketing.
Each participant completes a memory task, repeated about one day later, and a preference task (\cref{fig:user}). Full results are in supplementary materials.

\paragraph{Task 1: memory.}
Participants watch a stream of 64 ads, nine seconds each, including 50 target ads from our method or a baseline, a setup adapted from image memorability studies~\cite{isola2013memorable,khosla2015lamem}.
Six to eight ads after each target, they see the product photograph and answer whether it appeared and which point the ad made them remember: the goal, one of two other selling points, or ``cannot recall''.
One day later, they answer the same questions with the same options without seeing the ads again, a delayed test used for creative ads~\cite{till2005recall}.
Participants recall the goal most often from our ads in both tests, and the gap is significant against every baseline (\cref{fig:user}a, supplementary materials).

\paragraph{Task 2: preference.}
Participants compare 60 pairs of ads across ten comparisons: our method against the three baselines and five ablation variants, the open-source version against the Qwen baseline, and a single run against its group-refined output.
For each pair, they see the product, its goal, and the two ads in random order, and choose which ad is better and which conveys the goal more strongly.
Participants prefer our ad over every baseline on both questions (\cref{fig:user}b).
To test whether the VLM judges agree with human evaluation, both judges also score the 120 ads. A judge prefers the ad with the higher mean of the four metrics for the better ad and the higher GC for the goal.
Across all ten comparisons, the judges' mean scores favor the same method as the participants on both questions, and \cref{tab:agree} reports their agreement with the participant majorities.

\subsection{Generality and Limitations}
\label{sec:exp_general}
\label{sec:exp_open}

\begin{figure}[t]
\centering
\includegraphics[width=\linewidth]{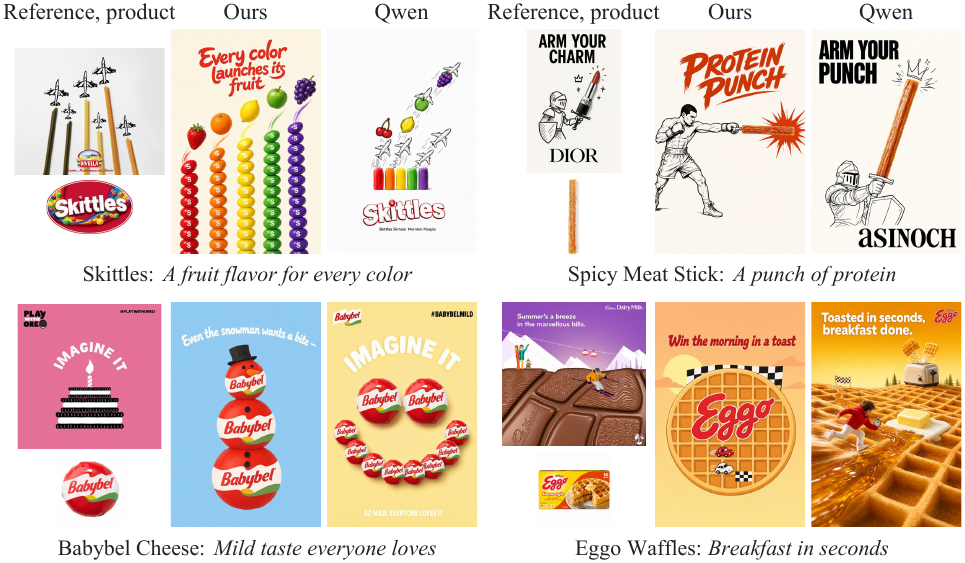}
\caption{Fully open-source version against Qwen.}
\label{fig:open_source}
\end{figure}

\paragraph{Open-source models.} We replace every model with an open-source one: Qwen3.8-27B for all agents and Qwen-Image-2.1 for Painter.
On the 232 pairs, with the goals selected by this version also given to the Qwen baseline, it outperforms the Qwen baseline on all four metrics under both judges (\cref{tab:open,fig:open_source}), which demonstrates that the gain does not depend on a proprietary model.
\begin{table}[t]
\centering
\caption{Fully open-source version against Qwen.}
\label{tab:open}
\setlength{\tabcolsep}{5pt}
\resizebox{\linewidth}{!}{%
\begin{tabular}{lcccccccc}
\toprule
& \multicolumn{4}{c}{Claude} & \multicolumn{4}{c}{Gemini} \\
\cmidrule(lr){2-5}\cmidrule(lr){6-9}
Method & IC $\uparrow$ & AA $\uparrow$ & CI $\uparrow$ & GC $\uparrow$ & IC $\uparrow$ & AA $\uparrow$ & CI $\uparrow$ & GC $\uparrow$ \\
\midrule
Qwen               & 4.46 & 5.18 & 6.18 & 5.44 & 3.49 & 5.25 & 6.25 & 5.44 \\
Ours (open-source) & \textbf{5.87} & \textbf{5.81} & \textbf{6.38} & \textbf{5.99} & \textbf{5.16} & \textbf{6.41} & \textbf{6.77} & \textbf{6.16} \\
\bottomrule
\end{tabular}}
\end{table}

\paragraph{Applications.} The framework can transfer one reference to several products (\cref{fig:same_ref_products}), several references to one product, or one reference to one product with several goals (\cref{fig:teaser}, bottom right).
Beyond ads, it also works for book covers, film posters, and album covers.
Examples of these applications are in supplementary materials.

\paragraph{Limitations.}
\begin{figure}[t]
\centering
\includegraphics[width=\linewidth]{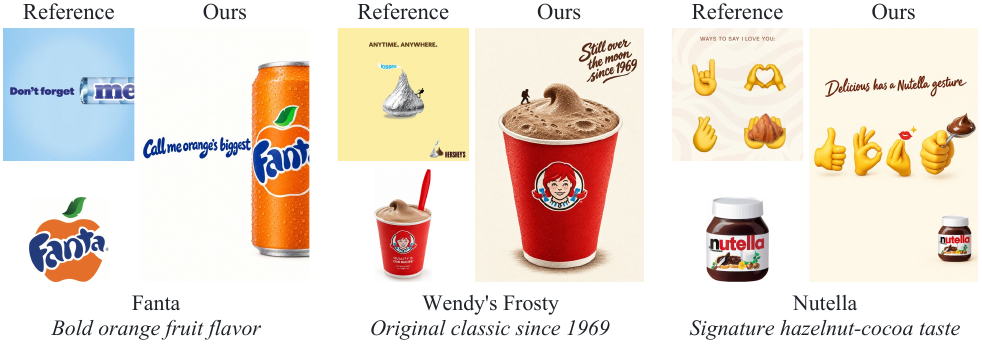}
\caption{Carriers that depend on language and culture.}
\label{fig:limitations}
\end{figure}

A carrier works through what viewers already recognize, which can differ across cultures and languages (\cref{fig:limitations}).
The Fanta and Frosty ads rely on English wordplay, ``Fan'' in the brand name and the idiom ``over the moon'' tied to the 1969 moon landing.
The gestures in the Nutella ad, such as the thumbs-up and the OK sign, mean ``delicious'' only in some cultures.

\section{Conclusion}
\label{sec:conclusion}

We introduced goal-conditioned redesign, which transfers the design knowledge of a reference advertisement, rather than its picture, to a new product with its own advertising goal.
Concept-Knowledge Design Encoding records the creative role and the elements to keep or redesign, and multi-level verification checks this knowledge by redrawing the reference, checking each output, and comparing outputs across products.
Our method achieves higher Idea Consistency and Goal Communication than existing methods, and viewers recall its advertising goal best, both immediately and one day later.
In future work, we plan to retrieve references automatically and combine several references; the explicit design knowledge also lets designers edit what is kept before generation.

\section{LLM Usage Statement}
We used the large language model ChatGPT and the agent harnesses Claude Code and Codex to assist with editing and refining author-produced text, related work and citations, code, experiments, figures, data, and research ideas and conclusions.
The authors take full responsibility for all submitted content.

{
    \small
    \bibliographystyle{ieeenat_fullname}
    \bibliography{AdRecast}
}

\clearpage
\appendix
\renewcommand{\thefigure}{S\arabic{figure}}
\renewcommand{\thetable}{S\arabic{table}}
\setcounter{figure}{0}
\setcounter{table}{0}
\renewcommand{\floatpagefraction}{0.7}
\renewcommand{\dblfloatpagefraction}{0.7}
\twocolumn[{%
\renewcommand\twocolumn[1][]{#1}%
\begin{center}
{\Large\textbf{\thetitle}\\
\vspace{0.5em}Supplementary Material\\}
\vspace{1.0em}
\includegraphics[width=\textwidth]{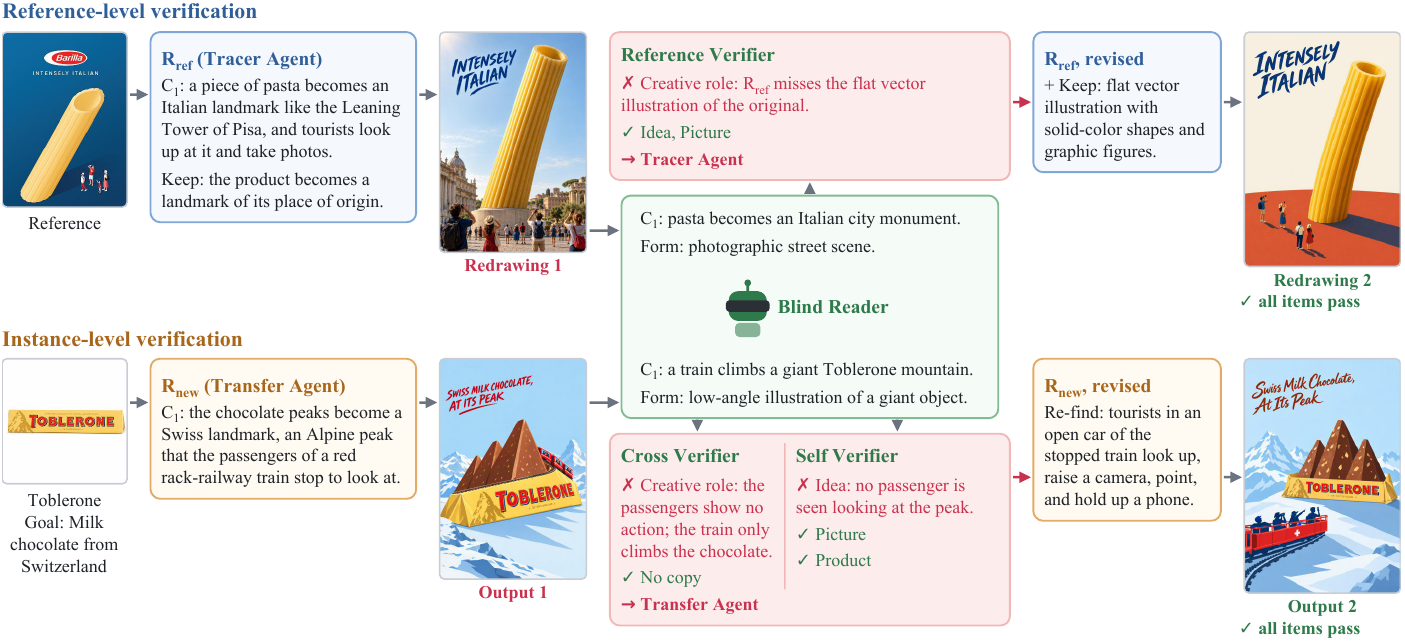}
\captionof{figure}{A complete example.}
\label{fig:supp_example}
\end{center}
\vspace{1em}
}]

\section{A Complete Example}
\label{sec:supp_example}

\Cref{fig:supp_example} follows the pair at the top left of Fig.~1 of the main paper through \refcheck{} and \instcheck{}, and \cref{tab:supp_example} lists its design knowledge $R_{\text{ref}}$ and $R_{\text{new}}$.
The reference is a Barilla ad that conveys an intense Italian identity with a giant penne leaning like the Tower of Pisa; the new product is Toblerone, with the goal ``Milk chocolate from Switzerland''.
Transfer receives $R_{\text{ref}}$ as text, without the reference image or its picture description; the slogan appears only as the element marked \emph{Rewrite}, which is replaced by a new slogan for $g$.

\begin{table}[!t]
\centering
\caption{Design knowledge of \cref{fig:supp_example}, abridged.}
\label{tab:supp_example}
\scriptsize
\setlength{\tabcolsep}{3pt}
\begin{tabular}{@{}>{\raggedright\arraybackslash}p{0.17\linewidth}>{\raggedright\arraybackslash}p{0.385\linewidth}>{\raggedright\arraybackslash}p{0.385\linewidth}@{}}
\toprule
 & $R_{\text{ref}}$ (Barilla) & $R_{\text{new}}$ (Toblerone) \\
\midrule
Goal in $C_0$ & Intense Italian identity & Milk chocolate from Switzerland \\
$C_1$ & The pasta becomes a landmark of Italy, its place of origin: a Leaning Tower of Pisa. & The chocolate becomes a landmark of Switzerland, its place of origin: an Alpine peak. \\
\midrule
\emph{Keep} & \multicolumn{2}{>{\raggedright\arraybackslash}p{0.79\linewidth}@{}}{The product becomes a landmark of its place of origin.} \\
\emph{Keep} & \multicolumn{2}{>{\raggedright\arraybackslash}p{0.79\linewidth}@{}}{Flat vector illustration with solid-color shapes and graphic figures.} \\
\emph{From product} & A giant ridged pasta tube, leaning like the tower & A giant row of Toblerone peaks, shaped like summits \\
\emph{Re-find} & Tourists taking photos of it, marking an Italian sight & Tourists on a Swiss rack railway, marking a Swiss sight \\
\emph{Rewrite} & INTENSELY ITALIAN & SWISS MILK CHOCOLATE, AT ITS PEAK \\
\bottomrule
\end{tabular}
\end{table}

The Tracer Agent records the operation, one element of the creative role, as a \emph{Keep} element of $R_{\text{ref}}$: the product becomes a landmark of its place of origin.
In \refcheck{}, the Render Agent redraws the reference from $R_{\text{ref}}$ alone.
The first redrawing conveys this operation but is a photographic street scene, so the Reference Verifier finds that it does not match the flat vector illustration of the reference.
The Tracer Agent revises $R_{\text{ref}}$ by adding this presentation form as a second \emph{Keep} element, and the second redrawing passes.

The Transfer Agent keeps both \emph{Keep} elements, takes the triangular peaks from Toblerone, finds tourists on a Swiss rack railway, and rewrites the slogan.
In \instcheck{}, the Blind Reader reads the first output as a train climbing a chocolate mountain.
The Cross Verifier finds that the passengers show no sightseeing action, so the Toblerone hardly reads as a landmark; the Self Verifier finds no passenger looking at the peak as $C_1$ states.
Both verdicts go to the Transfer Agent, which revises the \emph{Re-find} element so that the tourists look up, raise a camera, and point; the second output passes.

\twocolumn[{%
\centering
\includegraphics[width=\textwidth]{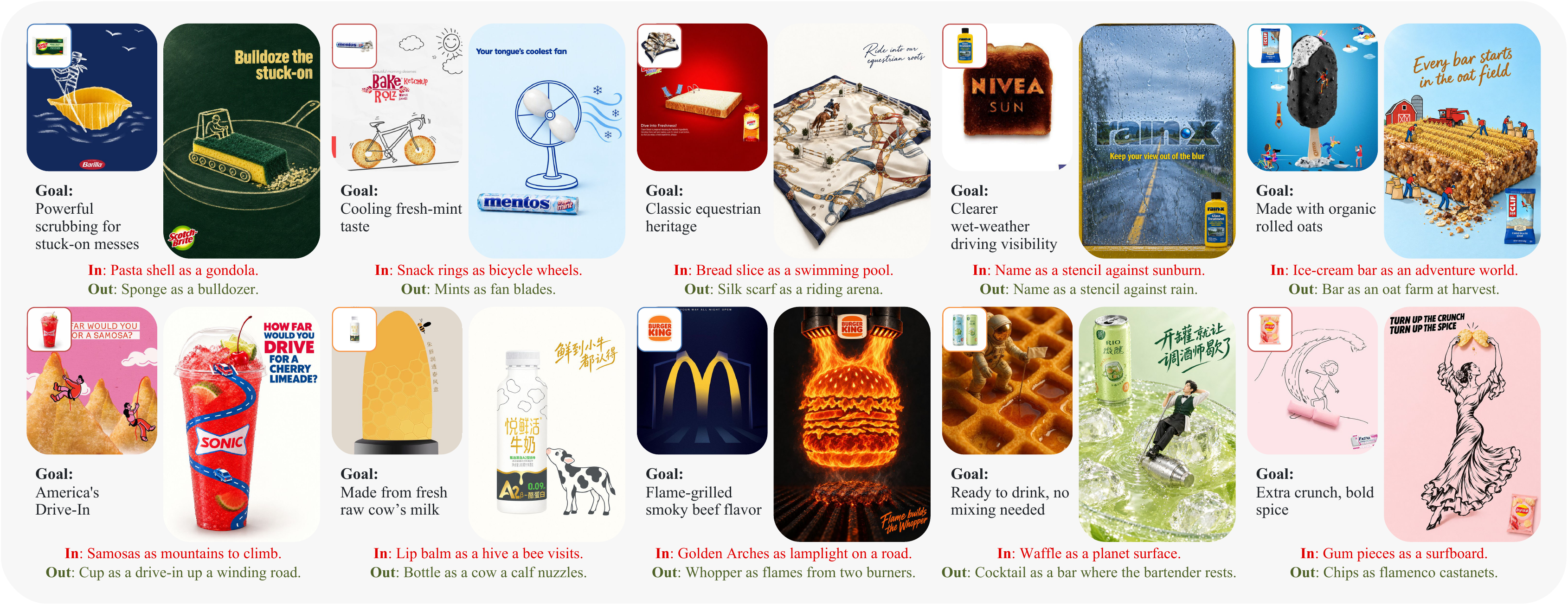}
\captionof{figure}{More results of our method. \textbf{In}, \textbf{Out}: the role of the product in the reference and in our output.}
\label{fig:supp_results}
\vspace{0.4em}
\includegraphics[width=\textwidth]{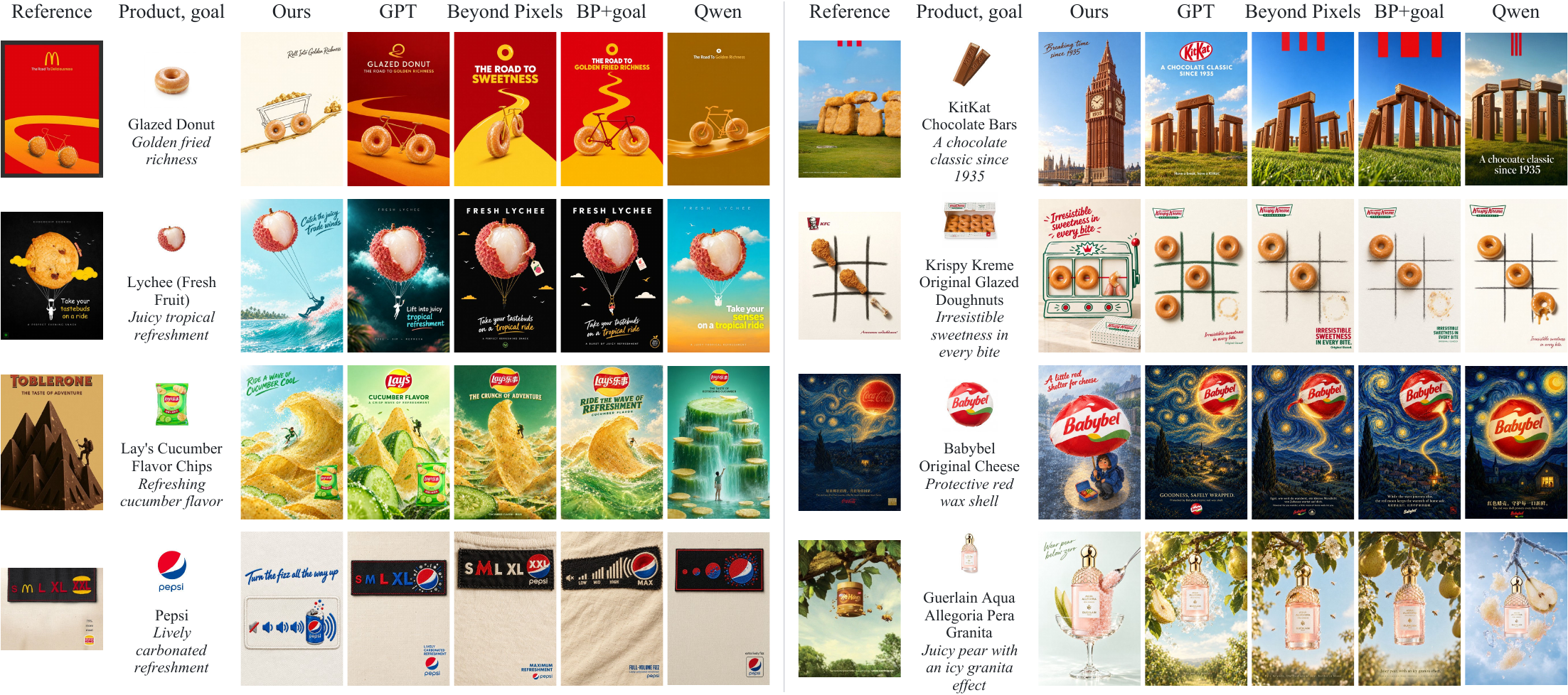}
\captionof{figure}{More comparisons with the baselines. BP+goal: \cref{sec:supp_bpgoal}.}
\label{fig:supp_baselines}
\vspace{0.8em}
}]

\section{More Results and Comparisons with Baselines}
\label{sec:supp_results}
\label{sec:supp_baselines}

\Cref{fig:supp_results} shows further outputs of our method.
\Cref{fig:supp_baselines} shows further pairs for Fig.~4 of the main paper.

\paragraph{Inputs of the baselines.}
The GPT and Qwen language models receive both the reference and product photographs and the goal.
GPT invokes its image-generation tool in the same request, so its prompt reaches the image model within one call; Qwen passes its prompt and the product photograph to the image model.
Beyond Pixels runs its four released prompts (Perception, Transfer, Generation, and Diagnostic) in a loop: a failed diagnosis returns to the stage at fault, with the same budget as our framework, two redraws and two revisions.
The image-generation step of Beyond Pixels also receives the product photograph.

\paragraph{Statistical tests.} 
For Table~1 of the main paper and \cref{tab:supp_bpgoal}, we use two-sided paired Wilcoxon signed-rank tests on the 232 matched pairs for each comparison of our method with a baseline. Holm correction is applied jointly to the 32 tests: four baselines (GPT, Qwen, Beyond Pixels, and BP+goal), four metrics, and two judges; all corrected $p<10^{-6}$.

\begin{table}[!t]
\centering
\caption{Scores of our method by category, with the number of pairs. Bold: highest per column within each block. $^*$: above all three baselines, $p<0.05$ (paired Wilcoxon).}
\label{tab:supp_breakdown}
\setlength{\tabcolsep}{3pt}
\resizebox{\linewidth}{!}{%
\begin{tabular}{@{}lcccccccc@{}}
\toprule
& \multicolumn{4}{c}{Claude} & \multicolumn{4}{c}{Gemini} \\
\cmidrule(lr){2-5}\cmidrule(lr){6-9}
Category & IC $\uparrow$ & AA $\uparrow$ & CI $\uparrow$ & GC $\uparrow$ & IC $\uparrow$ & AA $\uparrow$ & CI $\uparrow$ & GC $\uparrow$ \\
\midrule
All pairs (232) & 7.40$^*$ & 6.92$^*$ & 7.49$^*$ & 7.28$^*$ & 7.59$^*$ & 8.18$^*$ & 8.41$^*$ & 7.71$^*$ \\
\midrule
\multicolumn{9}{@{}l}{\emph{Product domain}} \\
Food and beverages (127) & 7.57$^*$ & 6.96$^*$ & 7.50$^*$ & 7.26$^*$ & 7.63$^*$ & 8.13$^*$ & 8.47$^*$ & 7.79$^*$ \\
Personal care and beauty (38) & 7.42$^*$ & 6.97$^*$ & 7.61$^*$ & 7.21$^*$ & \textbf{8.11}$^*$ & \textbf{8.47}$^*$ & 8.50$^*$ & \textbf{7.89}$^*$ \\
Household goods (21) & 7.19$^*$ & 6.81$^*$ & 7.43 & 7.24$^*$ & 7.86$^*$ & 8.38$^*$ & \textbf{8.62}$^*$ & 7.71$^*$ \\
Fashion and sports (13) & \textbf{7.69}$^*$ & \textbf{7.15} & \textbf{7.77} & 7.38$^*$ & 7.92 & 8.31 & 8.46 & 7.31 \\
Electronics and entertainment (33) & 6.76$^*$ & 6.70$^*$ & 7.27 & \textbf{7.39}$^*$ & 6.52$^*$ & 7.85$^*$ & 7.88$^*$ & 7.36$^*$ \\
\midrule
\multicolumn{9}{@{}l}{\emph{Reference}} \\
Reference with a clear goal (192) & 7.34$^*$ & \textbf{6.94}$^*$ & 7.47$^*$ & \textbf{7.28}$^*$ & 7.43$^*$ & 8.11$^*$ & \textbf{8.41}$^*$ & 7.68$^*$ \\
Reference without a clear goal (40) & \textbf{7.70}$^*$ & 6.85$^*$ & \textbf{7.60}$^*$ & \textbf{7.28}$^*$ & \textbf{8.35}$^*$ & \textbf{8.50}$^*$ & 8.38$^*$ & \textbf{7.88}$^*$ \\
\bottomrule
\end{tabular}}
\end{table}

\paragraph{Scores by category.}
\Cref{tab:supp_breakdown} splits the 232 pairs of Table~1 of the main paper by the domain of the product and by whether the reference conveys a clear goal (\cref{sec:supp_annotation}).
Service brands are included in electronics and entertainment.

\begin{figure*}[t]
\centering
\includegraphics[width=\textwidth]{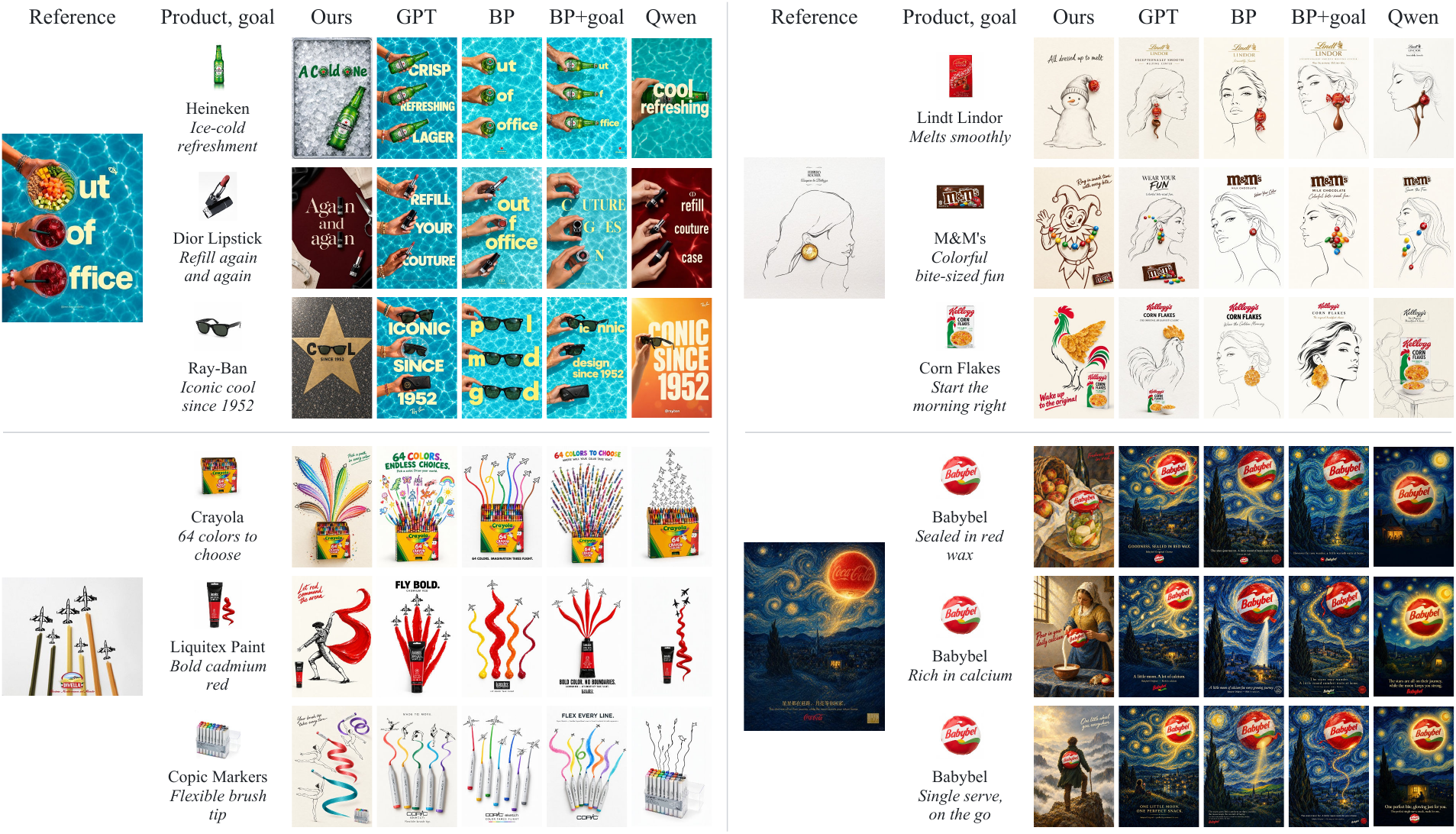}
\caption{Baselines on the groups. BP: Beyond Pixels~\cite{xu2026beyondpixels}; BP+goal: \cref{sec:supp_bpgoal}.}
\label{fig:supp_group_baselines}
\end{figure*}

\paragraph{Baselines on the groups.}
\Cref{fig:supp_group_baselines} shows the baselines on four groups.
Across the products and goals of a group, the baselines keep the carrier and scene of the reference, whereas our method redesigns the picture for each.

\subsection{Beyond Pixels with the Goal}
\label{sec:supp_bpgoal}

Beyond Pixels~\cite{xu2026beyondpixels} has no input for a goal (Sec.~1 of the main paper).
BP+goal appends the goal to its only text input, \texttt{\{The Target Subject\}}, e.g., ``Babybel Original Cheese --- Rich in calcium'', and otherwise runs as Beyond Pixels with the same budget.
On the 232 pairs of Table~1 of the main paper (\cref{tab:supp_bpgoal}; outputs in \cref{fig:supp_baselines}), the goal raises GC over Beyond Pixels under both judges, yet BP+goal stays below our method on all four metrics.

\begin{table}[t]
\centering
\caption{BP+goal on the 232 pairs of Table~1 of the main paper; the other rows are those of Table~1.}
\label{tab:supp_bpgoal}
\setlength{\tabcolsep}{5pt}
\resizebox{\linewidth}{!}{%
\begin{tabular}{lcccccccc}
\toprule
& \multicolumn{4}{c}{Claude} & \multicolumn{4}{c}{Gemini} \\
\cmidrule(lr){2-5}\cmidrule(lr){6-9}
Method & IC $\uparrow$ & AA $\uparrow$ & CI $\uparrow$ & GC $\uparrow$ & IC $\uparrow$ & AA $\uparrow$ & CI $\uparrow$ & GC $\uparrow$ \\
\midrule
GPT       & 4.89 & 5.74 & 7.06 & 5.97 & 3.94 & 6.09 & 7.41 & 5.88 \\
Qwen      & 4.42 & 5.24 & 6.33 & 5.47 & 3.56 & 5.34 & 6.38 & 5.54 \\
Beyond Pixels~\cite{xu2026beyondpixels} & 4.74 & 5.34 & 7.16 & 4.55 & 4.01 & 5.96 & 7.62 & 4.38 \\
BP+goal   & 5.41 & 6.01 & 7.05 & 6.16 & 3.68 & 6.24 & 7.80 & 5.72 \\
Ours  & \textbf{7.40} & \textbf{6.92} & \textbf{7.49} & \textbf{7.28} & \textbf{7.59} & \textbf{8.18} & \textbf{8.41} & \textbf{7.71} \\
\bottomrule
\end{tabular}}
\end{table}

Its Transfer step writes the goal into the intended message, but the prompt builds that message on the reference: the new carrier must support ``the same relational logic'', the subject and the carrier must take the ``EXACT'' composition, tonality, and typography of the reference, and the result must have ``the same psychological impact''.
In \cref{fig:supp_baselines,fig:supp_group_baselines}, BP+goal keeps nearly the same picture as Beyond Pixels, with the carrier and scene of the reference; the goal reaches the ad mainly as a slogan printed on this picture, without changing what the picture shows.
The Babybel set shows this most clearly: the three goals give nearly the same starry night, differing only in the slogan.

Our framework takes the goal as a separate input: without the reference image, the Transfer Agent keeps only the creative role, then finds the carrier and writes the slogan for the goal (Sec.~3.2 of the main paper), and the Self Verifier checks that the output conveys it.

\section{User Study}
\label{sec:supp_user}

\paragraph{Procedure.}
Task~1 takes about 18 minutes, the delayed test about 8 minutes, and Task~2 about 20 minutes.
Before Task~1 and Task~2, participants state their age group (18--24, 25--34, 35--44, or 45 or above), whether they have studied or worked in design, advertising, or marketing, and whether they are practitioners or researchers in computer vision or graphics.
Each task opens with an example that is not part of the study, and each part, including the delayed test, contains one attention-check question, ``This is an attention-check question. Please choose `I am answering carefully','' with the options ``I did not read the question clearly'', ``I am answering carefully'', and ``None of the above''.

\paragraph{Task 1 and delayed test.}
Each participant sees 50 target ads, one per product; the method shown with each product rotates across participants in a Latin square, so that each participant sees every method on 12 or 13 products.
The target ads play in a stream of 64 ads, each shown large for 9 seconds followed by 0.8 seconds of blank, with a photograph of the advertised product next to it and no pause or going back.
The stream opens with seven warm-up ads and ends with seven filler ads, drawn for each participant from 40 ads of other products made by the four methods in equal shares; the order of the targets and the choice and order of the warm-up and filler ads are random for each participant.
From the first target ad on, the stream stops after every ad for a question on the product of an ad six to eight ads earlier (seven on average), so that every warm-up and target ad is asked about once; ten further questions ask about products not in the stream.
Each question shows only the product photograph and asks ``Did this product appear in the ads you just saw?'' (appeared / did not appear) and, if it appeared, ``Which point about this product did that ad make you remember?''
The options are the goal and two other selling points of the product in random order, followed by ``cannot recall''.
With the attention check, each participant answers 68 questions; only the 50 on target ads are analyzed.
About one day later, without seeing any ad again, participants answer the same two questions with the same options for the 50 target products in random order, mixed with ten products not shown in Task~1, 61 questions in total; the first question becomes ``Did this product appear in the ads of the last questionnaire?''.

\paragraph{Task 2.}
Each question shows a product with its name and goal and two ads A and B, and asks ``Which ad is better?'' with the hint ``Overall, which ad do you think is done better?'', and ``Which conveys the communication goal more strongly?'' with the hint ``After seeing the ads, which one makes the point written above easier to understand and remember?''.
Each participant sees our ad as A in half of the pairs and as B in the other half.

\begin{table}[!t]
\centering
\caption{Results of the preference task.}
\label{tab:supp_user}
\setlength{\tabcolsep}{4pt}
\resizebox{\linewidth}{!}{%
\begin{tabular}{llccc}
\toprule
& Method & Pairs & Better (\%) & Goal (\%) \\
\midrule
\multirow{3}{*}{Baselines}
& GPT             & 7 & 67 & 74 \\
& Qwen            & 5 & 73 & 65 \\
& Beyond Pixels~\cite{xu2026beyondpixels} & 7 & 71 & 82 \\
\midrule
\multirow{5}{*}{Ablations}
& W/o Reference Verifier & 4 & 65 & 58 \\
& W/o Instance Verifier & 4  & 66   & 63 \\
& C-K chain $\rightarrow$ Beyond Pixels schema & 7 & 72 & 69 \\
& StrongPrompt & 6 & 64 & 67 \\
& Equal-Budget Loop & 7 & 62 & 59 \\
\midrule
& Ours (open-source) vs.\ Qwen & 6 & 73 & 80 \\
& Ours (group-refined) vs.\ Ours & 7 & 71 & 66 \\
\bottomrule
\end{tabular}}
\end{table}

\begin{table}[!t]
\centering
\caption{Goal recall and retention in the memory task. Now and 1 day: share of the 625, 625, 626, and 624 target questions of each method answered with the goal.}
\label{tab:supp_memory_retention}
\small
\setlength{\tabcolsep}{3pt}
\begin{tabular}{@{}lrrrr@{}}
\toprule
Method & \shortstack{Now\\(\%)} & \shortstack{1 day\\(\%)} & \shortstack{Correct in both /\\correct immediately} & \shortstack{Retention\\(\%)} \\
\midrule
Ours & \textbf{66.4} & \textbf{72.8} & $372 / 415$ & \textbf{89.6} \\
GPT & 60.2 & 63.7 & $312 / 376$ & 83.0 \\
Qwen & 60.1 & 59.7 & $315 / 376$ & 83.8 \\
Beyond Pixels & 39.3 & 52.1 & $208 / 245$ & 84.9 \\
\bottomrule
\end{tabular}
\end{table}

\paragraph{Memory.}
Our method achieves the highest goal recall both shortly after each target ad and one day later (\cref{tab:supp_memory_retention}).
The gap against each baseline is significant in both tests ($p<0.05$): we resample the 50 participants with replacement 10,000 times, and the 95\% interval of the gap excludes zero against every baseline.
Matching each participant's responses for the same product across the two tests, 89.6\% of the responses that are correct in the immediate test remain correct one day later for our method, compared with 83.0\%--84.9\% for the baselines, which suggests that our method helps viewers form more stable and lasting memories of the advertising goal.

Delayed recall is higher than immediate recall for three of the four methods (columns Now and 1 day in \cref{tab:supp_memory_retention}).
This increase is not explained solely by more products being recognized at the delayed test: among the 496 participant--product pairs in which the product is reported as seen in both tests, goal recall for our method still rises from 79.4\% to 86.7\%.
In addition, for our method, 35 of the 78 responses marked ``cannot recall'' in the immediate test are correct one day later.
Unlike the delayed test, the immediate test is interleaved with an ongoing stream of ads; we hypothesize that interference and fatigue may lower immediate performance, while memory consolidation and practice from the first test may raise delayed performance, and the present study cannot distinguish these factors.

\paragraph{Preference.}
\Cref{tab:supp_user} lists the results of Task~2, including the comparisons with the ablation variants, the open-source version, and group-refined outputs.
Both judges also score the 120 ads of Task~2 on IC, AA, CI, and GC as in Sec.~4.1 of the main paper, using the goal shown to the participants.
A judge prefers the ad with the higher mean of the four metrics for the better ad and the higher GC for the goal; a tied score counts as disagreement.
Over the ten comparisons, the mean judge margin and the participant win share point in the same direction, with Spearman correlations of 0.89 for the better ad and 0.94 for the goal.
Two different participants give the same answer on the same pair in 62\% of cases for the better ad and 68\% for the goal.

\begin{figure*}[p]
\centering
\includegraphics[width=\textwidth]{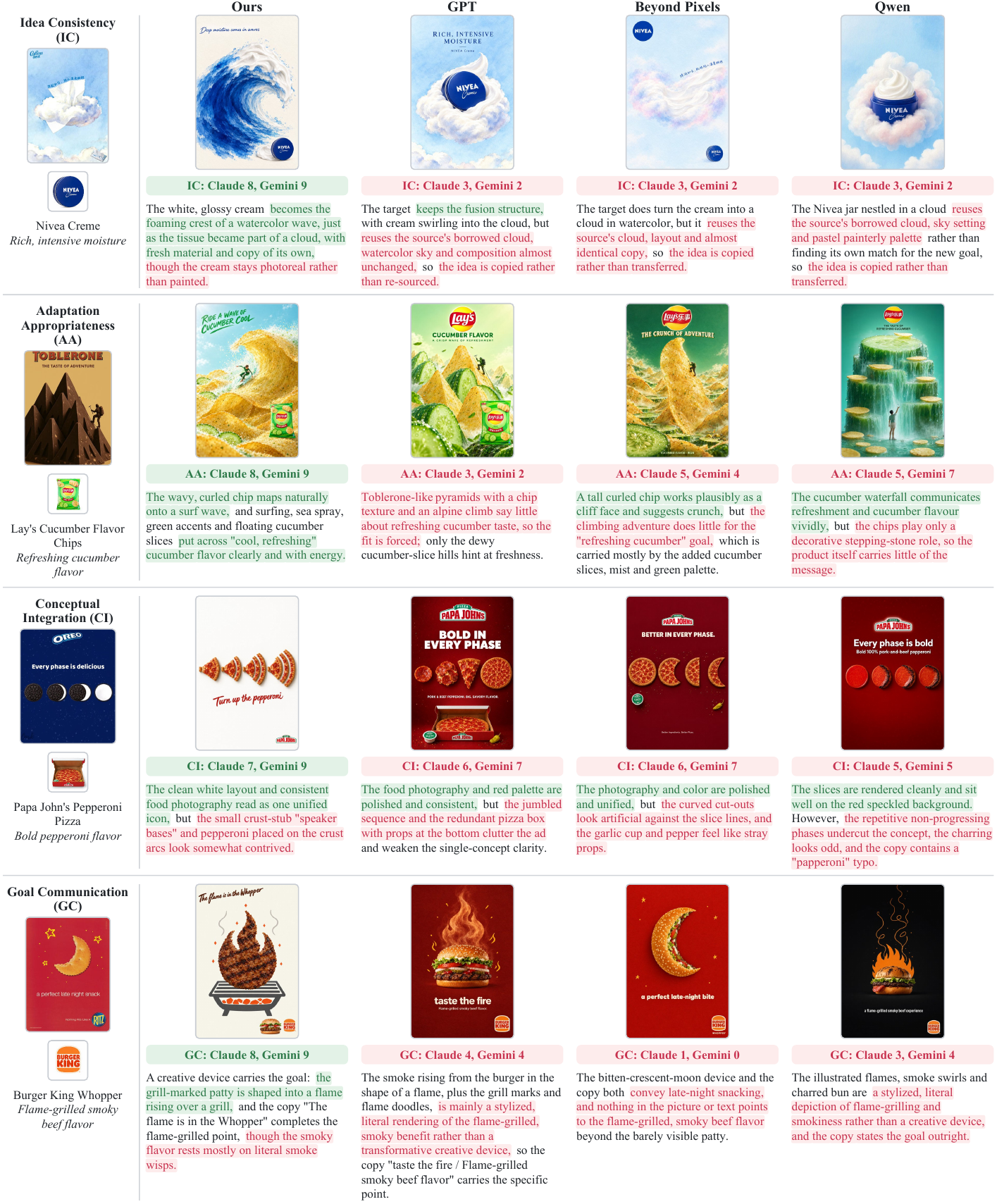}
\caption{Judges' scores and Claude's reasoning. Red: marked down; green: credited.}
\label{fig:supp_judge}
\end{figure*}

\section{Judges}
\label{sec:supp_judges}

\paragraph{Evaluation protocol.}
Each judge scores an ad independently.
IC, AA, and CI are scored in one call, and GC in a separate call without the reference ad.
Method names and generation traces are withheld.
An unparsable response or a score outside $[0,10]$ triggers a retry.
The prompts of both judges are in the accompanying file \texttt{AdRecast\_prompts.md}.

\paragraph{Judges' reasoning.}
\Cref{fig:supp_judge} shows one pair per metric, with the scores of both judges and Claude's reasoning.
On IC, the baselines are marked down for keeping the cloud of the reference.
On AA, the mountain climb kept by GPT and Beyond Pixels says little about a refreshing cucumber taste.
On CI, the judges mark down flaws of execution, such as the cut-outs across the slice lines in Beyond Pixels.
On GC, judged without the reference, the flames that GPT and Qwen draw around the burger leave the goal to the copy.

\section{Cost and Failures}
\label{sec:supp_cost}

\paragraph{Accounting.}
We record API calls, generated images, input and output tokens reported by the APIs, and wall-clock time.
Calls include image generation; the GPT baseline invokes its image tool within a single API request.
Internal reading and verification are included, while evaluation-only calls are excluded.
For our method, \cref{tab:supp_cost_methods} reports instance-stage costs without \groupcheck{} (its cost is in \cref{sec:supp_group}), including all within-run revisions and redraws, with and without the usage of preceding failed runs; reference preparation is reported separately in \cref{tab:supp_cost}.
The Ours rows report the actual budget usage recorded during agent execution.

\begin{table}[!t]
\centering
\caption{Cost per pair. Ours covers the instance stage, excludes reference preparation, and includes within-run revisions. Tokens in thousands.}
\label{tab:supp_cost_methods}
\setlength{\tabcolsep}{3pt}
\resizebox{\linewidth}{!}{%
\begin{tabular}{@{}lccccc@{}}
\toprule
Method & Calls & Images & In & Out & Time (min) \\
\midrule
GPT & 1.00 & 1.0 & 6.3 & 0.6 & 0.9 \\
Qwen & 2.00 & 1.0 & 2.9 & 1.1 & 4.2 \\
Beyond Pixels & 11.04 & 3.1 & 38.6 & 16.8 & 4.9 \\
BP+goal & 10.97 & 3.1 & 38.8 & 17.0 & 5.6 \\
StrongPrompt & 2.10 & 1.0 & 7.8 & 3.7 & 1.1 \\
Equal-Budget Loop & 10.96 & 3.0 & 59.1 & 10.5 & 4.6 \\
\midrule
Ours: excl. prior failed runs & 14.74 & 2.38 & 88.4 & 17.3 & 5.82 \\
Ours: incl. prior failed runs & 15.90 & 2.57 & 95.3 & 18.8 & 6.25 \\
\bottomrule
\end{tabular}}
\end{table}

\begin{table}[!b]
\centering
\caption{Average calls and tokens (in thousands) per agent. Per-pair costs exclude preceding attempts; reference preparation is separate. Painter calls are images.}
\label{tab:supp_cost}
\setlength{\tabcolsep}{3pt}
\resizebox{\linewidth}{!}{%
\begin{tabular}{@{}lcccccc@{}}
\toprule
 & \multicolumn{3}{c}{Per reference} & \multicolumn{3}{c}{Per pair} \\
\cmidrule(lr){2-4}\cmidrule(lr){5-7}
Agent & Calls & In & Out & Calls & In & Out \\
\midrule
Tracer Agent & 1.52 & 7.3 & 2.5 & -- & -- & -- \\
Ideator Agent & -- & -- & -- & 1.00 & 2.6 & 0.7 \\
Transfer Agent & -- & -- & -- & 1.84 & 13.1 & 3.7 \\
Render Agent & 1.59 & 3.1 & 1.0 & 2.38 & 8.0 & 1.2 \\
Painter & 1.59 & 0.5 & 2.3 & 2.38 & 5.5 & 3.3 \\
Blind Reader & 1.59 & 4.9 & 2.1 & 2.38 & 7.7 & 3.1 \\
Reference Verifier & 1.59 & 9.4 & 2.3 & -- & -- & -- \\
Cross Verifier & -- & -- & -- & 2.38 & 38.3 & 1.8 \\
Self Verifier & -- & -- & -- & 2.38 & 13.0 & 3.4 \\
\midrule
Total & 7.87 & 25.3 & 10.3 & 14.74 & 88.4 & 17.3 \\
Time (min) & \multicolumn{3}{c}{2.82} & \multicolumn{3}{c}{5.82} \\
\bottomrule
\end{tabular}}
\end{table}

\paragraph{Revisions and reruns.}
When verifiers identify problems at several levels, the furthest-upstream responsible agent is revised first, and instance-level feedback attributed to the Tracer Agent terminates that branch.
Of the 232 evaluated images, 208 come from the first run, 20 from the second, and four from the third, for a total of 260 attempts.
The 24 pairs requiring a rerun (10.3\%) account for 26 preceding failed runs and 2 interrupted runs.

\paragraph{Reference reuse and agent breakdown.}
\Cref{tab:supp_cost} separates reference preparation, shared across products, from transfer and \instcheck{} for each pair.
The reference columns include the construction of all 158 verified reference caches.
The Cross and Self Verifiers account for most language-model input tokens at this stage and run in parallel.

\paragraph{Comparison with the baselines.}
Our instance stage spends more calls and time than direct prompting because it transfers and verifies the design knowledge.
The main paper's 2.6 images per pair is the retry-inclusive row: 552 images from the 232 final runs plus 44 from prior failed runs, or $596/232\approx2.57$.
The Equal-Budget Loop uses three images per pair, more than this budget (Sec. 4.3 of the main paper), while its token and time budgets differ.
The time of the Qwen baseline adds its language-model call to the drawing time of Qwen-Image-2.1 (\cref{sec:supp_models}), without the queueing of the local image service.

\section{Annotation of the Reference Set}
\label{sec:supp_annotation}
\begin{figure}[!t]
\centering
\includegraphics[width=\linewidth]{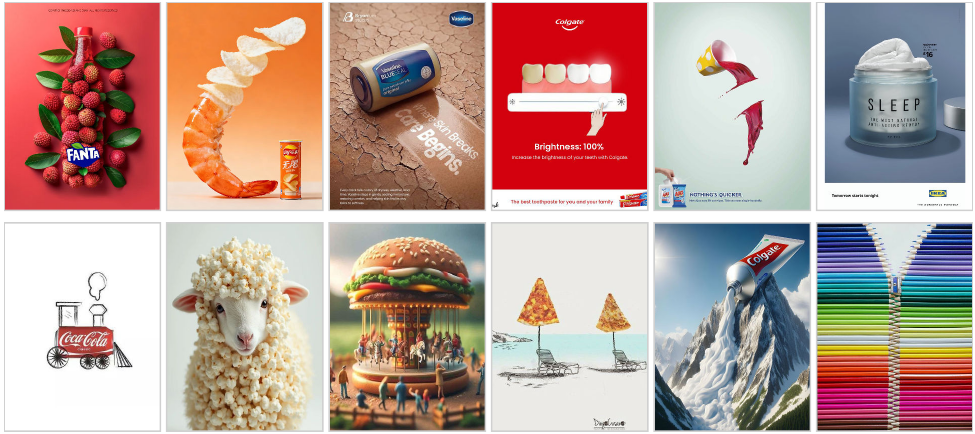}
\caption{Annotated references. \textbf{Top}: clear goal (seven of seven votes). \textbf{Bottom}: no clear goal (at least six of seven).}
\label{fig:supp_annotation}
\end{figure}

Seven practitioners with professional design experience assign each of the 2,194 collected reference ads to one of two classes.
An ad is labeled \emph{with a clear advertising goal} if a viewer can tell which quality of the product it conveys, and \emph{creative but without a clear goal} if it uses a creative idea that does not lead the viewer to a specific claim about the product.
Annotators see the ads one at a time, record the file number of each ad under its class, and may add a note on images that look odd or have low quality.

\Cref{fig:supp_annotation} shows examples of both classes.
At least four of the seven annotators label 1,681 ads as having a clear goal; 1,352 ads receive at least five such votes and 364 receive all seven.
Both classes serve as references, since the goal of the new ad comes from the product rather than from the reference; 125 of the 158 references in the test pairs belong to the first class.

\begin{figure*}[p]
\centering
\includegraphics[width=\textwidth]{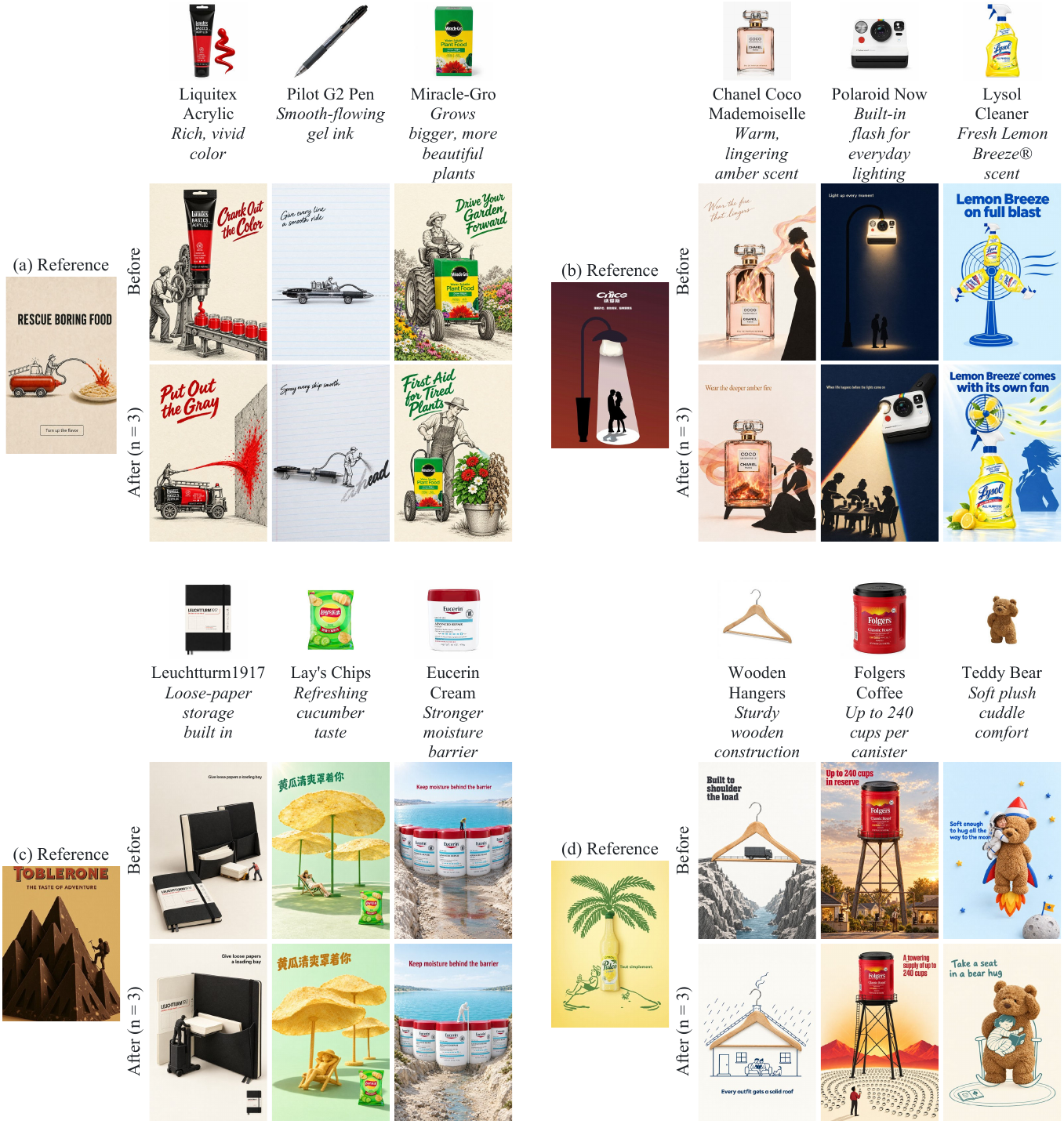}
\caption{More groups. \textbf{Before}: each product transferred alone; \textbf{After}: in one group.}
\label{fig:supp_group_review}
\end{figure*}

\section{Multi-Correspondence Verification}
\label{sec:supp_group}

The scores in Table 3 of the main paper are not directly comparable to those in Table 1: the 30 groups comprise 150 pairs, only 37 of which also appear in Table 1. The different pair compositions therefore lead to differences in the reported scores.

\Cref{fig:supp_group_review} shows more groups of Sec.~4.4 of the main paper.
At $n=3$ and $n=5$, the Main Agent averages 3.7 and 4.2 calls per group, and 0.9 and 1.7 branches are returned to the Transfer Agent, respectively.
The Tracer Agent revises $R_{\text{ref}}$ in one third of the groups in both settings.
\Cref{tab:supp_cost_group} gives the incremental cost of adding \groupcheck{} to the shared initial outputs of the 30 groups.
The increments include Main Agent calls, \refcheck{} again after the Tracer Agent revises $R_{\text{ref}}$, and all subsequent branch revisions.
Time is measured from recorded per-step durations, taking the longest parallel member branch in each group round and the longer of the concurrent Cross and Self checks.
The similar quality at $n=3$ and $n=5$ in Table~3 of the main paper, together with the lower overhead at $n=3$, supports using a small group when generation cost matters.

\begin{table}[!t]
\centering
\caption{Additional cost per group of \groupcheck{}. Tokens in thousands; time follows the model-call critical path.}
\label{tab:supp_cost_group}
\setlength{\tabcolsep}{4pt}
\begin{tabular}{@{}lrr@{}}
\toprule
Additional resource & $n=3$ & $n=5$ \\
\midrule
Calls & 20.6 & 26.3 \\
Images & 3.0 & 3.8 \\
Input tokens & 231.9 & 354.8 \\
Output tokens & 23.6 & 29.6 \\
Time (min) & 6.56 & 9.57 \\
\bottomrule
\end{tabular}
\end{table}

\begin{figure*}[p]
\centering
\includegraphics[width=0.8\textwidth]{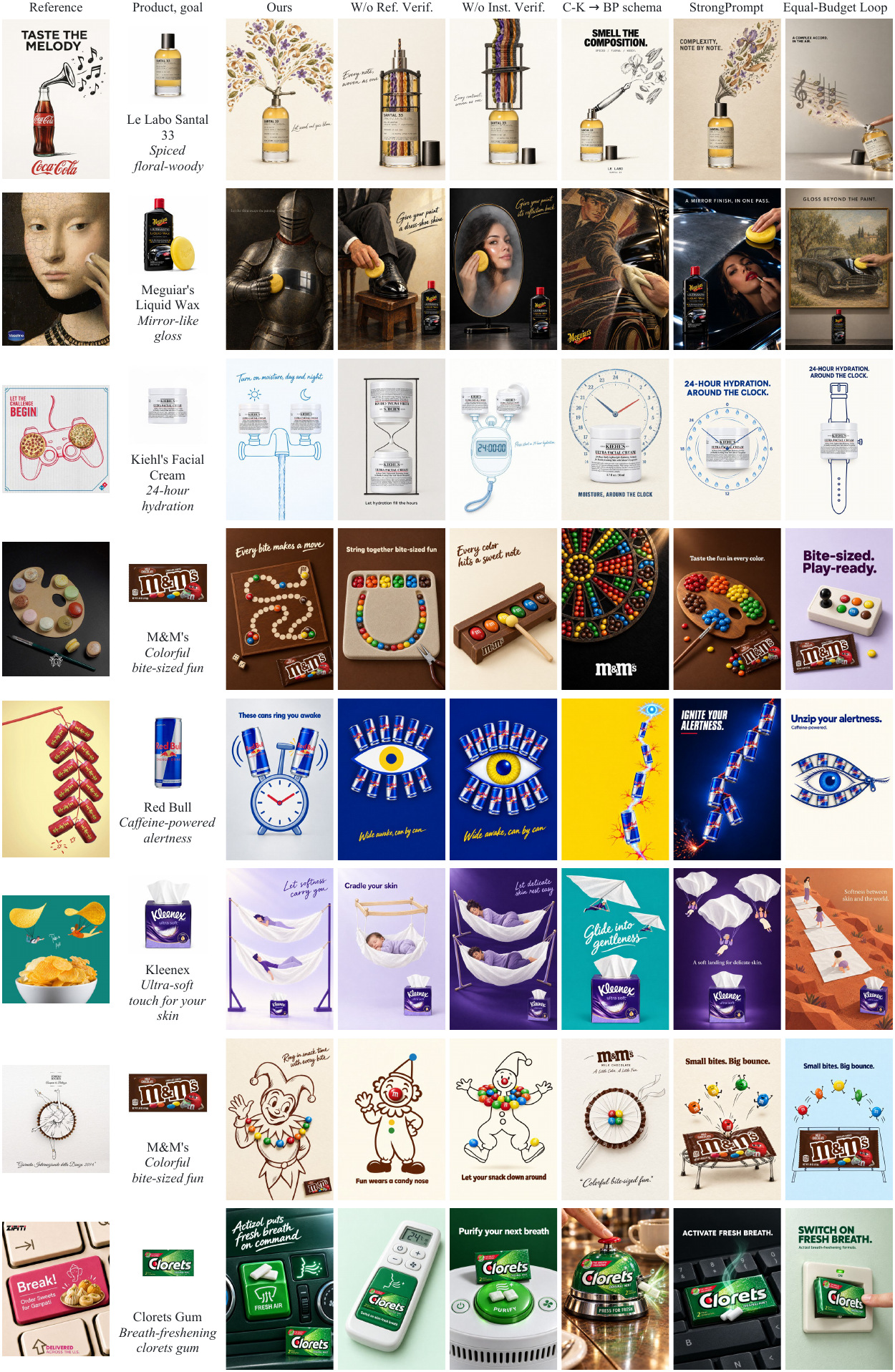}
\caption{More qualitative ablations (1/2).}
\label{fig:supp_ablation_a}
\end{figure*}

\begin{figure*}[t]
\centering
\includegraphics[width=0.8\textwidth]{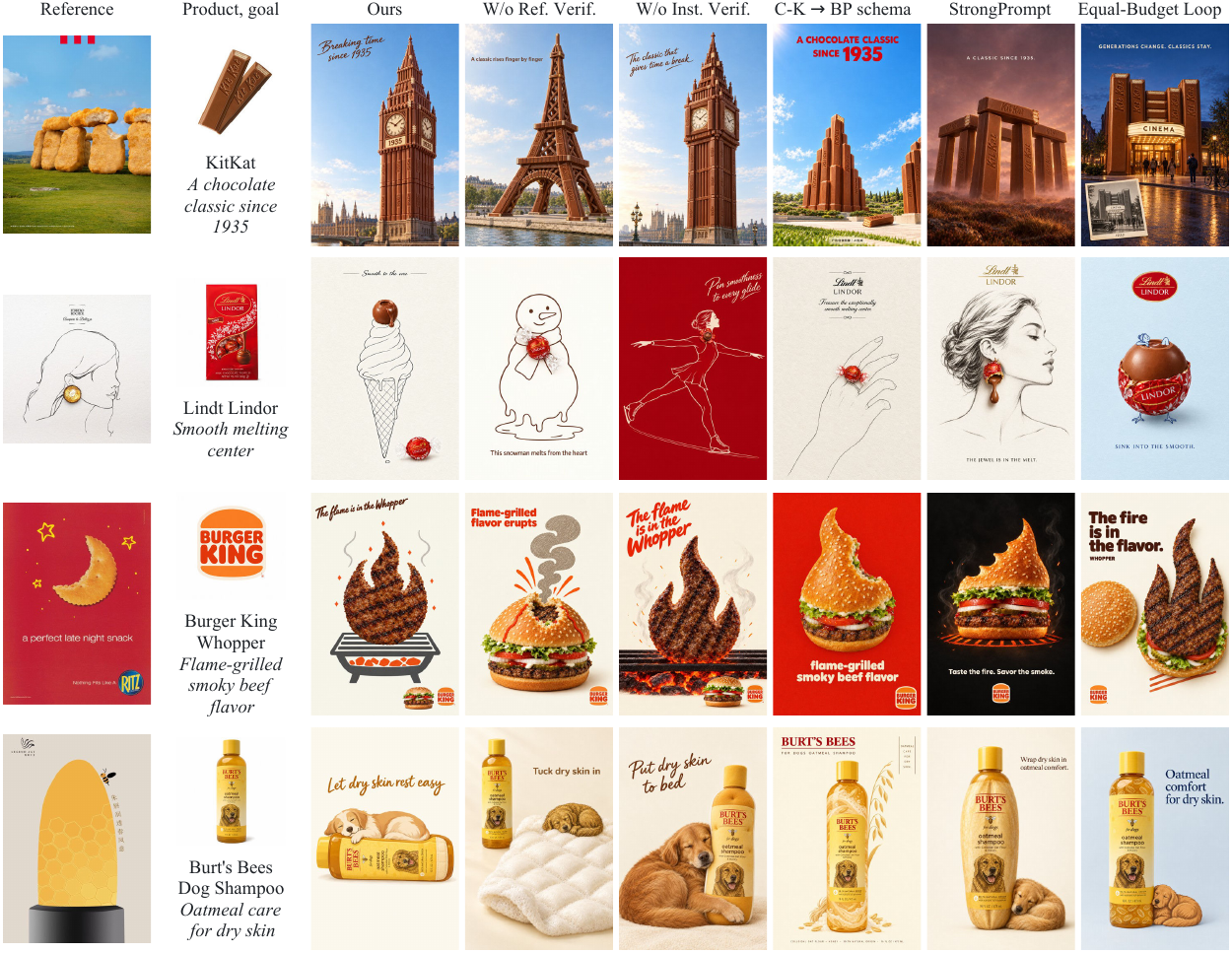}
\caption{More qualitative ablations (2/2).}
\label{fig:supp_ablation_b}
\end{figure*}

\section{Ablation Study}
\label{sec:supp_ablation}
\label{sec:supp_ablation_qual}

The prompts of the five variants in Sec.~4.3 of the main paper are in \texttt{AdRecast\_prompts.md}.

\paragraph{Verifiers on the affected pairs.}
\begin{table}[!t]
\centering
\caption{Verifier ablations on the affected pairs. Bold: the higher of two rows. $^*$: differs from ours, $p<0.05$ (paired Wilcoxon).}
\label{tab:supp_affected}
\setlength{\tabcolsep}{3pt}
\resizebox{\linewidth}{!}{%
\begin{tabular}{@{}lcccccccc@{}}
\toprule
& \multicolumn{4}{c}{Claude} & \multicolumn{4}{c}{Gemini} \\
\cmidrule(lr){2-5}\cmidrule(lr){6-9}
Variant & IC $\uparrow$ & AA $\uparrow$ & CI $\uparrow$ & GC $\uparrow$ & IC $\uparrow$ & AA $\uparrow$ & CI $\uparrow$ & GC $\uparrow$ \\
\midrule
\multicolumn{9}{@{}l}{\emph{94 pairs affected without the Reference Verifier}} \\
W/o Reference Verifier & 6.78$^*$ & 6.63 & 6.91$^*$ & 7.09 & 6.98$^*$ & 7.78$^*$ & 7.60$^*$ & 7.43 \\
Ours                   & \textbf{7.45} & \textbf{6.86} & \textbf{7.48} & \textbf{7.11} & \textbf{7.84} & \textbf{8.31} & \textbf{8.51} & \textbf{7.51} \\
\midrule
\multicolumn{9}{@{}l}{\emph{128 pairs affected without instance-level verification}} \\
W/o Instance Verifier  & 6.94$^*$ & 6.78 & 7.13$^*$ & 7.16 & 6.93$^*$ & 7.80$^*$ & 7.86$^*$ & 7.52 \\
Ours                   & \textbf{7.35} & \textbf{6.86} & \textbf{7.45} & \textbf{7.18} & \textbf{7.60} & \textbf{8.14} & \textbf{8.39} & \textbf{7.57} \\
\bottomrule
\end{tabular}}
\end{table}

\Cref{tab:supp_affected} lists the scores of the two verifier ablations and our method on the affected pairs in Sec.~4.3 of the main paper.

\paragraph{Qualitative results.}
\Cref{fig:supp_ablation_a,fig:supp_ablation_b} show further outputs of the five variants in Sec.~4.3 of the main paper.

\begin{table}[!t]
\centering
\caption{Models and settings.}
\label{tab:supp_models}
\small
\setlength{\tabcolsep}{4pt}
\begin{tabular}{@{}lll@{}}
\toprule
 & Main & Open-source \\
\midrule
All agents & GPT-5.6-Sol & Qwen3.8-27B \\
Reasoning effort & default & medium \\
Painter & GPT-Image-2.5 & Qwen-Image-2.1 \\
Output size & 1024$\times$1536 & 1696$\times$2528 \\
Image quality & \texttt{high} & -- \\
Judges & \multicolumn{2}{l}{Claude-Opus-5.5, Gemini-4-Argon} \\
\midrule
Revisions per stage & \multicolumn{2}{l}{2} \\
Returns per group & \multicolumn{2}{l}{2} \\
Reruns of a failed run & \multicolumn{2}{l}{2} \\
\bottomrule
\end{tabular}
\end{table}

\begin{figure*}[t]
\centering
\includegraphics[width=\textwidth]{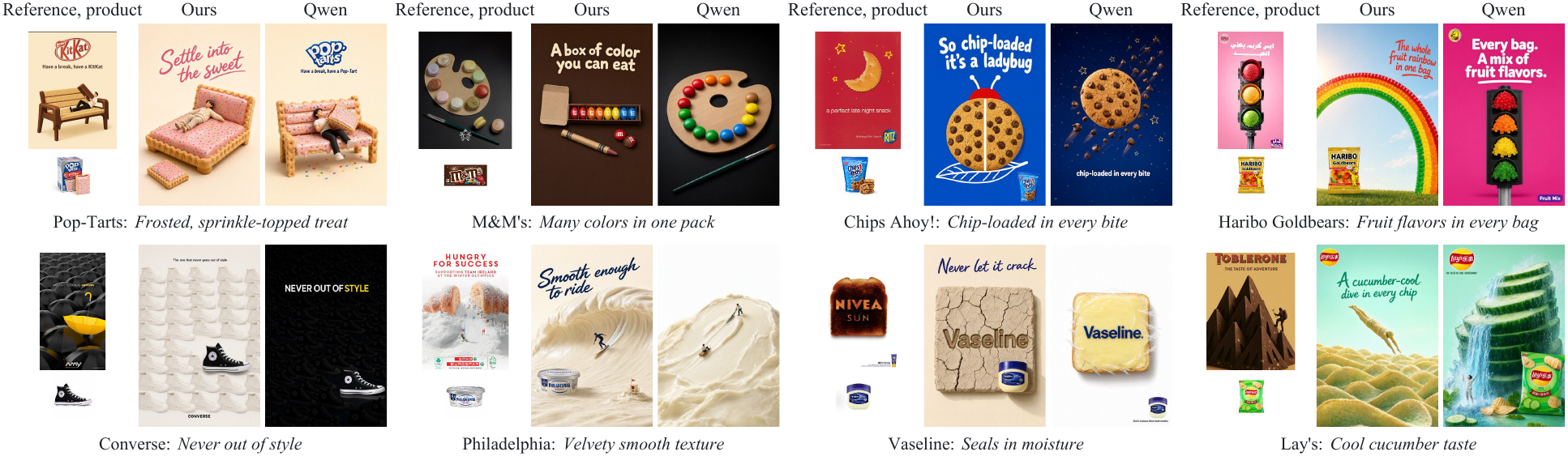}
\caption{Our fully open-source version (Ours) against the Qwen direct prompting baseline (Qwen).}
\label{fig:supp_open}
\end{figure*}
\begin{figure*}[t]
\centering
\includegraphics[width=0.85\textwidth]{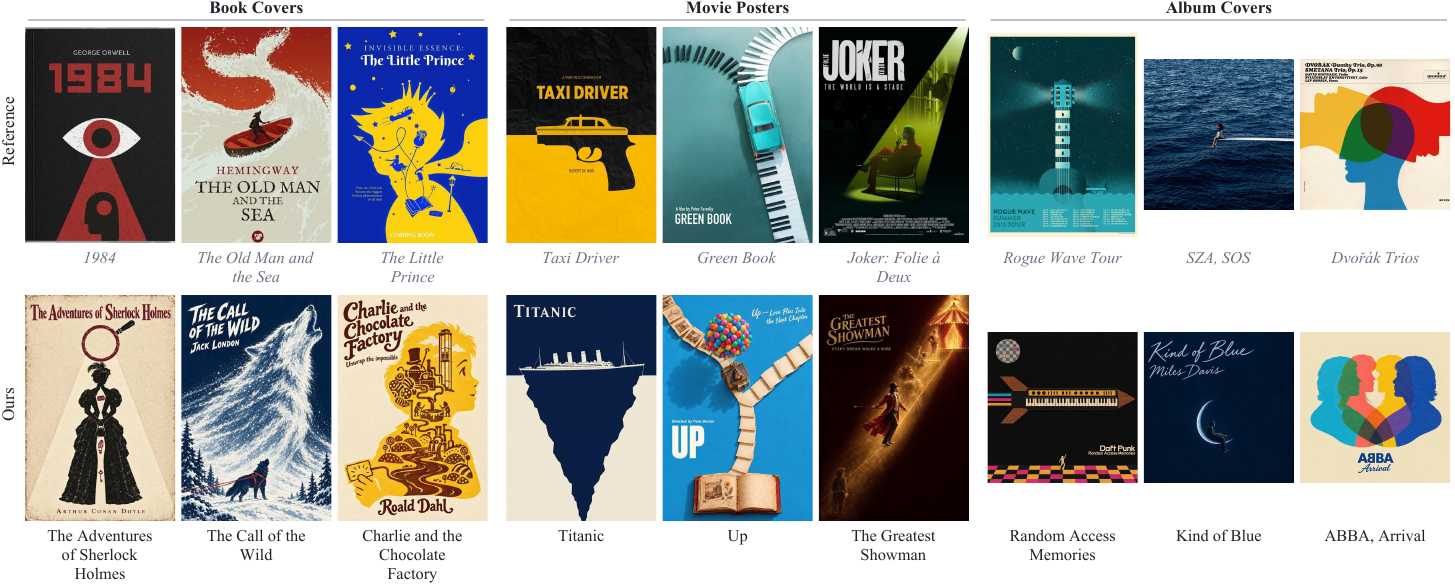}
\caption{Beyond ads.}
\label{fig:domains}
\end{figure*}

\section{Models and Settings}
\label{sec:supp_models}

\Cref{tab:supp_models} lists the models and settings of our framework and its open-source version.
All agents share one model, and sampling parameters are left at the provider defaults.
For a new ad, Painter edits the product photograph with the prompt, and each redraw also receives the previous output.
A redrawing of the reference is generated from the prompt alone, without the reference image or a product photograph, and each redraw starts anew, at the supported size closest to the reference aspect ratio.
Qwen-Image-2.1 runs locally on one NVIDIA RTX 6000D GPU (85\,GB) with 40 denoising steps and takes about three minutes per image.
Qwen3.8-27B is served on eight NVIDIA H20 GPUs. On average, a run of the open-source version makes 11.3 calls, each taking 189 seconds (median 140 seconds), and the single language-model call of the Qwen baseline takes 78 seconds.
The prompts of all agents, the baselines, the judges, and the ablation variants are in the accompanying file \texttt{AdRecast\_prompts.md}.

\section{Generality}
\label{sec:supp_general}

\paragraph{Open-source version.}
\Cref{fig:supp_open} shows further pairs of the fully open-source version against the Qwen baseline in Sec.~4.6 of the main paper.
Our open-source version uses Qwen3.8-27B for all agents and Qwen-Image-2.1 for Painter, while the Qwen baseline prompts the same two models directly (\cref{sec:supp_baselines}); both receive the same goal.

\paragraph{Beyond ads.}
Given the title and a short description of a book, a film, or an album in place of the product, the framework transfers the creative role of a reference cover or poster (\cref{fig:domains}).
For example, the taxi whose silhouette forms a gun in \emph{Taxi Driver} becomes a ship whose silhouette forms the iceberg below it for \emph{Titanic}.

\begin{figure}[t]
\centering
\includegraphics[width=\linewidth]{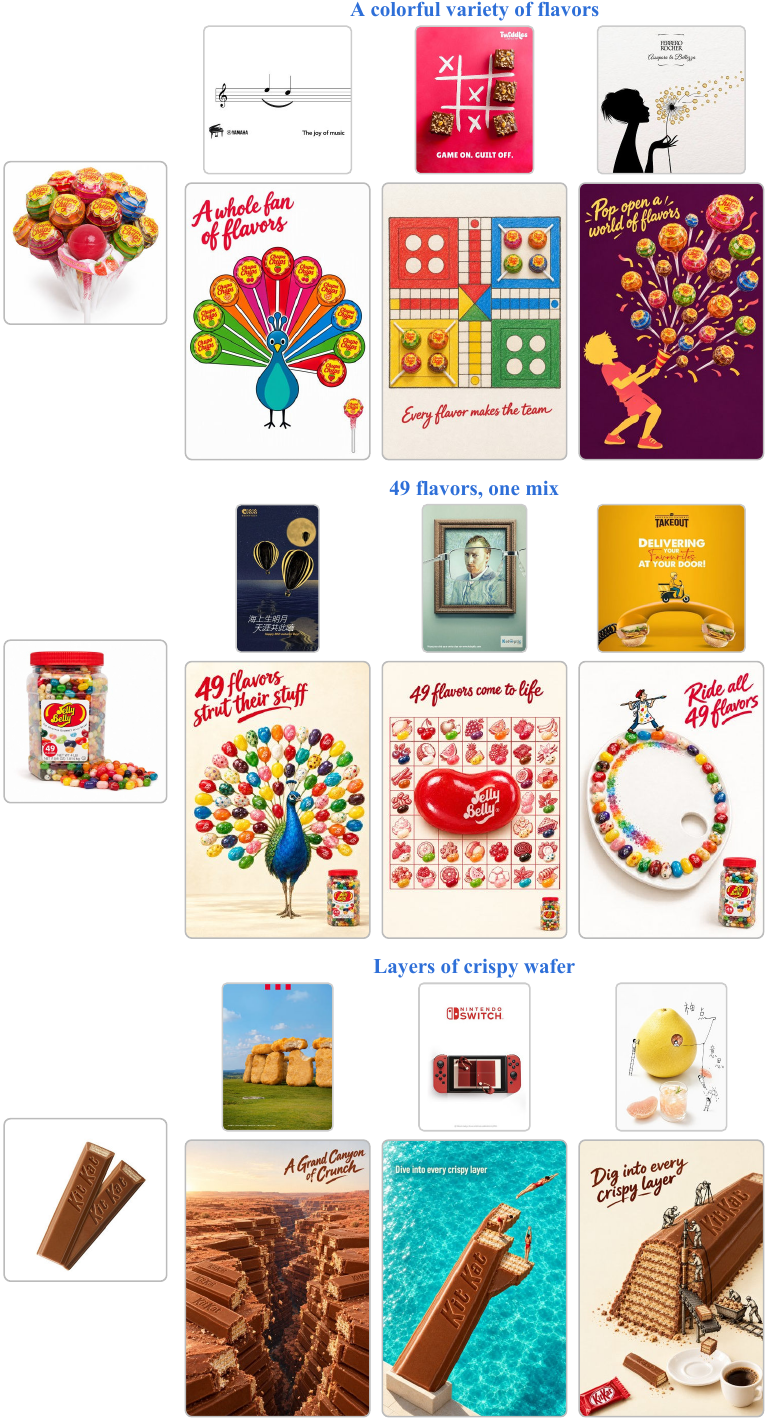}
\caption{One product, three references.}
\label{fig:app_refs}
\end{figure}

\begin{figure}[t]
\centering
\includegraphics[width=\linewidth]{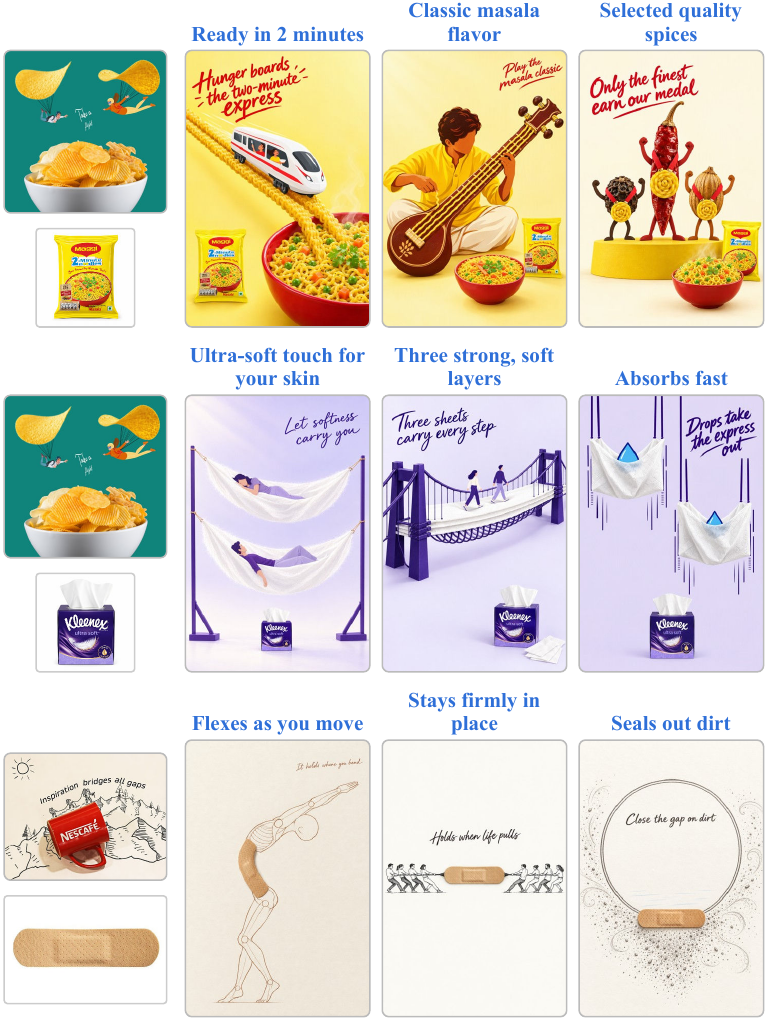}
\caption{One reference and one product, three goals.}
\label{fig:app_goals}
\end{figure}

\paragraph{Applications.}
\Cref{fig:app_refs,fig:app_goals} show more results with one product and several references, and with one reference and one product under several goals.

\end{document}